\documentclass[11pt,letterpaper]{article}
\usepackage{times}
\ifdefined\pdfglyphtounicode
  \InputIfFileExists{glyphtounicode-cmex.tex}{}{}
\fi
\usepackage[letterpaper,left=0.9in,right=0.9in,top=1in,bottom=0.85in,
            headheight=40pt,headsep=12pt]{geometry}
\usepackage{amsmath,amssymb,graphicx,booktabs,multirow}
\usepackage[table]{xcolor}
\usepackage[numbers,sort&compress]{natbib}
\usepackage{enumitem,fancyhdr}
\usepackage[format=plain,labelformat=simple,labelsep=period,compatibility=false]{caption}
\usepackage{float,placeins,tcolorbox}
\usepackage[hyphens]{url}
\definecolor{LinkBlue}{rgb}{0.21,0.49,0.74}
\definecolor{BrandOrange}{HTML}{FE3B1F}
\usepackage[breaklinks,colorlinks,allcolors=LinkBlue]{hyperref}
\setlist[itemize]{noitemsep,leftmargin=*,topsep=0pt}
\fancypagestyle{unitwmfirst}{%
  \fancyhead[L]{\includegraphics[height=9mm]{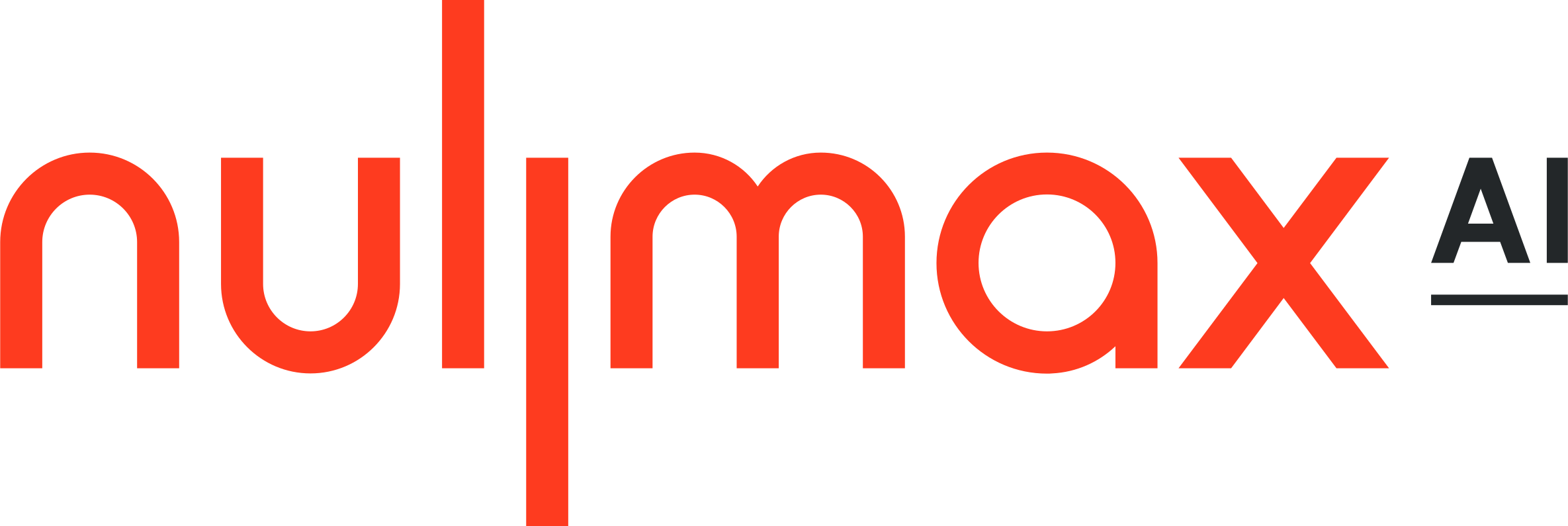}}%
}

\makeatletter
\renewcommand{\@maketitle}{%
  \null\vspace*{-26.4pt}%
  \begin{center}
    {\fontsize{18}{22}\selectfont\bfseries\@title\par}
    \vspace*{16pt}%
    {\large\lineskip .5em\begin{tabular}[t]{c}\@author\end{tabular}\par}
    \vskip .5em\vspace*{12pt}
  \end{center}%
}
\renewcommand{\@seccntformat}[1]{\csname the#1\endcsname.\nobreakspace}
\renewcommand{\section}{\@startsection{section}{1}{0pt}%
  {-10pt plus -2pt minus -2pt}{7pt}{\normalfont\large\bfseries}}
\renewcommand{\subsection}{\@startsection{subsection}{2}{0pt}%
  {-8pt plus -2pt minus -2pt}{5pt}{\normalfont\fontsize{11}{13.6}\selectfont\bfseries}}
\makeatother

\colorlet{AbstractBg}{BrandOrange!7!white}
\renewenvironment{abstract}{%
  \begin{tcolorbox}[colback=AbstractBg,colframe=AbstractBg,boxrule=0pt,arc=8pt,
    left=14pt,right=14pt,top=12pt,bottom=12pt,before skip=6pt,after skip=18pt]
  \normalfont\normalsize\setlength{\parindent}{0pt}\ignorespaces
}{\end{tcolorbox}}

\makeatletter
\renewenvironment{table}[1][tbp]{%
  \@float{table}[#1]\centering
  \begin{minipage}{0.84\linewidth}\centering
}{\end{minipage}\end@float}
\renewenvironment{figure}[1][tbp]{\@float{figure}[tbp]}{\end@float}
\makeatother
\newenvironment{unitwmmethodfigure}{%
  \par\addvspace{\intextsep}\noindent
  \begin{minipage}{\linewidth}\captionsetup{type=figure}
}{\end{minipage}\par\addvspace{\intextsep}}

\floatstyle{ruled}
\newfloat{algorithm}{htbp}{loa}
\floatname{algorithm}{Algorithm}
\floatstyle{plain}
\newcounter{procedureline}
\newlength{\procedureindent}
\newenvironment{algorithmic}[1][1]{%
  \setlength{\procedureindent}{0pt}\setcounter{procedureline}{0}%
  \begin{list}{}{\setlength{\itemsep}{0pt}\setlength{\parsep}{0pt}%
   \setlength{\partopsep}{0pt}\setlength{\topsep}{.2em}%
   \setlength{\labelsep}{.5em}\setlength{\labelwidth}{1.2em}%
   \setlength{\leftmargin}{1.7em}\setlength{\itemindent}{0pt}}%
}{\end{list}}
\newcommand{\Require}{\item[\textbf{Require:}]}
\newcommand{\Ensure}{\item[\textbf{Ensure:}]}
\newcommand{\State}{\stepcounter{procedureline}\item[{\footnotesize\arabic{procedureline}:}]\hskip\procedureindent\ignorespaces}
\newcommand{\Return}{\textbf{return} }
\newcommand{\Comment}[1]{\hfill$\triangleright$ #1}
\newcommand{\indentProcedure}{\addtolength{\procedureindent}{1.5em}}
\newcommand{\unindentProcedure}{\addtolength{\procedureindent}{-1.5em}}
\newcommand{\If}[1]{\State\textbf{if} #1 \textbf{then}\indentProcedure}
\newcommand{\Else}{\unindentProcedure\State\textbf{else}\indentProcedure}
\newcommand{\EndIf}{\unindentProcedure\State\textbf{end if}}
\newcommand{\For}[1]{\State\textbf{for} #1 \textbf{do}\indentProcedure}
\newcommand{\EndFor}{\unindentProcedure\State\textbf{end for}}

\newcommand{\paperTitle}{UniTWM: Unified Target-Centric World Modeling\\for Embodied Visual Tracking}
\title{\paperTitle}
\author{%
Jianan Zhang$^{1,4,*}$\hspace{1.8em}
Yitian Chen$^{2,4,*}$\hspace{1.8em}
Andrew Xu$^{3}$\hspace{1.8em}
Hailong Wang$^{4,\dagger}$\\
Yanan Zhang$^{1}$\hspace{1.8em}
Wei Jia$^{1,\ddagger}$\hspace{1.8em}
Erkang Cheng$^{4,\ddagger}$\\[9pt]
{\fontsize{10}{12}\selectfont
$^{1}$Hefei University of Technology\hspace{1.1em}
$^{2}$Fudan University\hspace{1.1em}
$^{3}$Henry M. Gunn High School\hspace{1.1em}
$^{4}$Nullmax}\\[10pt]
{\normalsize $^{*}$Equal contribution\quad
$^{\dagger}$Project lead\quad
$^{\ddagger}$Corresponding Author}
}

\date{}
\hypersetup{
  pdftitle={UniTWM: Unified Target-Centric World Modeling for Embodied Visual Tracking},
  pdfauthor={Jianan Zhang, Yitian Chen, Andrew Xu, Hailong Wang, Yanan Zhang, Wei Jia, Erkang Cheng},
  pdfsubject={Embodied visual tracking and target-centric world modeling},
  pdfkeywords={UniTWM, embodied visual tracking, world modeling, vision-language model}
}

\begin{document}
\maketitle
\thispagestyle{unitwmfirst}
\begingroup
\renewcommand{\thefootnote}{\fnsymbol{footnote}}
\footnotetext[1]{Work done during an internship at NullMax.}
\endgroup

\begin{abstract}

Language-guided embodied visual tracking requires following a designated person despite distractors, occlusions, and viewpoint changes. However, existing policies often rely on coarse target representations or external perception modules, while RGB-only prediction leaves the designated person's future spatial extent implicit. To address these limitations, we propose UniTWM, a unified target-centric world modeling framework that connects current target grounding, structured visual foresight, and tracking decisions. A unified spatiotemporal representation jointly models person segmentation, language-guided target selection, and future amodal target masks, with RGB prediction providing complementary scene context. This formulation grounds the target at pixel resolution and learns its spatial evolution beyond direct visibility. Foresight-conditioned decision making integrates current and historical target memory with predictive representations to guide tracking actions. Current and predictive features are obtained in a single forward pass through the shared world model, without external detectors or segmenters or iterative future-frame generation. On EVT-Bench, UniTWM achieves the highest success and tracking rates among compared single-view methods across all three tasks, exceeding the best compared multi-view success rate by 18.9 percentage points on ambiguity tracking. It also outperforms compared baselines on Gym-UnrealCV.

\par\medskip
{\normalfont\fontsize{9}{12}\selectfont\sffamily
  \textbf{Project Page:}\enspace
  \url{https://zjnhfut.github.io/unitwm/}\par}

\end{abstract}

\section{Introduction}
\label{sec:intro}

\begin{figure*}[t]
    \centering
    \includegraphics[width=\linewidth]{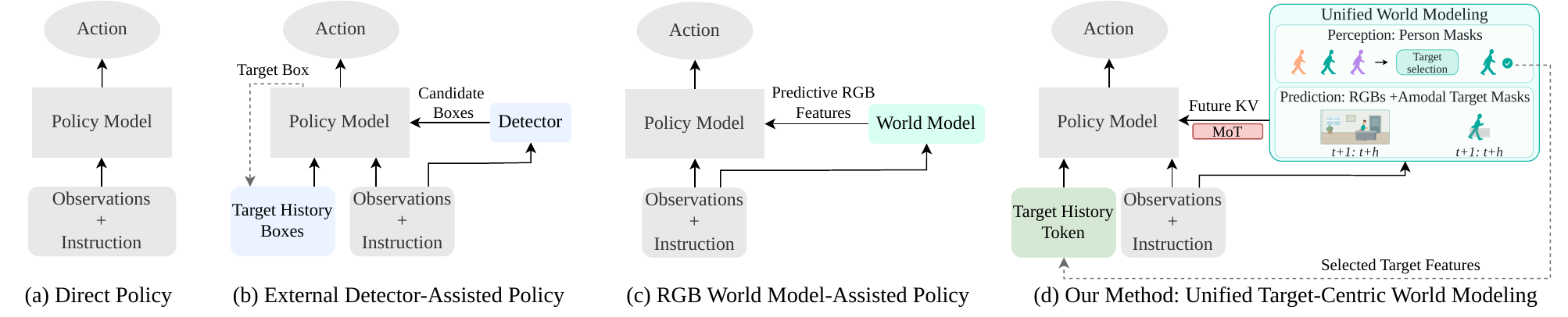}
    \caption{Representative policy architectures. (a) The policy directly maps observations and instructions to actions. (b) An external detector supplies candidate regions. (c) An RGB world model supplies predictive visual features. (d) UniTWM unifies current target perception and future prediction within a shared DiT to support action generation, without requiring an external detector.}
    \label{fig:comparison}
\end{figure*}

Embodied visual tracking (EVT) enables a mobile agent to continuously follow a designated moving target using onboard visual observations~\cite{ADVAT2019}. Following a person specified by a natural language instruction is particularly relevant to assistive and service robotics~\cite{TrackVLA2025}. Despite recent progress, reliable tracking remains challenging in crowded, dynamic environments: similar-looking people and crossing trajectories can cause identity confusion, while occlusions and viewpoint changes can interrupt visual contact~\cite{DistractionRobustActiveTracking2021,TrackVLAPlusPlus2025}. The agent must preserve the target's identity and maintain an appropriate following distance as both the robot and the target move. This requires accurate target perception and temporal reasoning from incomplete visual evidence.

Vision-language-action (VLA) policies map visual observations and language instructions to tracking actions (Fig.~\ref{fig:comparison}(a)). TrackVLA~\cite{TrackVLA2025} jointly learns target recognition and trajectory planning, while TrackVLA++~\cite{TrackVLAPlusPlus2025} incorporates spatial reasoning and target identification memory. However, recognition tokens and compact position representations do not explicitly delineate the target's image-space extent or distinguish its visible pixels from overlapping distractors.

To provide more explicit image-space grounding, some methods augment tracking policies with external perception modules (Fig.~\ref{fig:comparison}(b)). ReferTrack~\cite{ReferTrack2026} selects the instructed person from external detections and conditions tracking on the target and its box history. Other systems~\cite{FollowAnything2024,EmpoweringEVT2024} use segmentation masks from visual foundation models. However, these methods rely on spatial cues from separate perception modules and do not jointly model current target grounding and future spatial extent. Box-based interfaces further lack pixel-level separation of the target from background and overlapping people.

Beyond grounding the target in observed frames, world models and world-action models provide anticipatory context through future observation prediction~\cite{VPP2025,FasterWAM2026} (Fig.~\ref{fig:comparison}(c)). CST-WM~\cite{CSTWM2026} uses an action-conditioned world model to plan over future target evidence, including observability and apparent scale. However, RGB prediction alone neither explicitly assigns future pixels to the instructed person nor supervises its extent behind occluders. Mask prediction provides direct spatial supervision: in robotic manipulation, MWM~\cite{MWM2026} predicts future semantic masks, while MaskWAM~\cite{MaskWAM2026} jointly predicts RGB frames and masks. This motivates a unified model that identifies and segments the instructed person in current observations and predicts their future spatial extent.%

To this end, we introduce UniTWM, a target-centric world modeling framework that unifies current target perception, future prediction, and action generation for language-guided EVT (Fig.~\ref{fig:comparison}(d)). Through a unified spatiotemporal representation, UniTWM couples pixel-level target grounding with structured visual foresight, jointly learning current person instance segmentation, language-guided target selection, and future amodal target mask prediction. Current masks delineate visible person regions, while future amodal masks supervise the target's full image-space extent over time, including occluded regions~\cite{AmodalInstanceSegmentation2016,SemanticAmodalSegmentation2017}. Joint RGB prediction supplies complementary scene and appearance supervision.

We couple world modeling with the tracking policy through target memory and foresight-conditioned decision making. Target memory retains selected target representations across observations to provide current and historical context, while future hidden representations supply anticipatory cues. The policy integrates these complementary sources with RGB observations and the target instruction to generate tracking waypoints. At deployment, a single forward pass through the shared world model supplies both current and predictive features, without an external detector or segmenter and without iterative generation or decoding of future frames.

On EVT-Bench~\cite{TrackVLA2025}, UniTWM achieves success rates of 90.7\%, 73.9\%, and 76.4\% on single-target, distracted, and ambiguity tracking, respectively, outperforming ReferTrack~\cite{ReferTrack2026} in both success and tracking rates across all three tasks. On Gym-UnrealCV~\cite{UnrealCV2017}, it outperforms the compared baselines in episode length and success rate, reaching 99\% and 89\% success in single-target and distractor settings, respectively.

Our main contributions are as follows:
\begin{itemize}
\item We propose UniTWM, a target-centric world modeling framework that unifies current target perception, future prediction, and action generation for language-guided embodied visual tracking.
\item We develop a unified spatiotemporal representation that couples pixel-level target grounding with structured visual foresight, learning the target's spatial evolution beyond direct visibility through amodal mask prediction.
\item We couple world modeling with the tracking policy through target memory and foresight-conditioned decision making, integrating current, historical, and predictive target representations with one world-model forward pass and no external detector or segmenter.
\item We demonstrate improved tracking success on EVT-Bench and Gym-UnrealCV, with ablation studies further validating the effectiveness of our key designs.
\end{itemize}

\section{Related Work}
\label{sec:related_work}
\subsection{Embodied Visual Tracking}

Vision-and-language navigation (VLN) grounds instructions in visual observations for navigation in continuous environments~\cite{VLNCE2020}. EVT requires sustained target following, persistent identity maintenance, and adaptive motion control. AD-VAT~\cite{ADVAT2019} learns tracking policies through adversarial tracker--target interaction, and subsequent work introduces cooperating distractors to improve robustness~\cite{DistractionRobustActiveTracking2021}. RSPT~\cite{RSPT2023} combines environment reconstruction with target trajectory prediction to support tracking control.
Visual foundation models also support target localization and robust following~\cite{FollowAnything2024,EmpoweringEVT2024,OAVAT2026}. For language-guided following, TrackVLA~\cite{TrackVLA2025} learns recognition and action prediction, while TrackVLA++~\cite{TrackVLAPlusPlus2025} and ReferTrack~\cite{ReferTrack2026} incorporate temporal target information into action generation. USS~\cite{USS2026} additionally accepts explicit spatial target specifications. Our UniTWM combines historical target memory with predictive mask features to represent observed and anticipated states for language-guided tracking.

\subsection{World Models for Robot Learning}
In robotic manipulation, world models connect future observation prediction with action learning. UniPi~\cite{UniPi2023} extracts actions from video plans, GR-1~\cite{GR12024} jointly predicts observations and actions, and VPP~\cite{VPP2025} uses predictive features for control.
DiT4DiT~\cite{DiT4DiT2026} conditions action generation on intermediate video DiT features extracted in a single forward pass, while Fast-WAM~\cite{FastWAM2026} retains video co-training but omits future prediction at inference.
Mask-based approaches emphasize spatial structure: MWM~\cite{MWM2026} predicts future semantic masks, while MaskWAM~\cite{MaskWAM2026} jointly predicts RGB, masks, and actions with optional initial mask prompts.

In EVT, USS~\cite{USS2026} uses latent prediction as auxiliary training supervision, while CST-WM~\cite{CSTWM2026} plans over target visibility and apparent scale through model rollouts.
Our UniTWM unifies current target grounding and future amodal mask prediction in a shared model, learning predictive representations with explicit supervision of the designated person's spatial extent.

\subsection{Object-Centric Representations}
Object-centric representations expose task-relevant entities for embodied control. VIOLA~\cite{VIOLA2023} uses object-proposal features for manipulation, while GROOT~\cite{GROOT2023} constructs object-centric point clouds from segmentation masks. For target grounding, Follow Anything~\cite{FollowAnything2024} tracks segmented targets, and Zhong et al.~\cite{EmpoweringEVT2024} use text-conditioned masks as policy inputs. USS~\cite{USS2026} supports point, box, mask, or language prompts for target specification. These approaches differ in whether object structure is supplied as perceptual features or as an explicit target specification.

Temporal representations further preserve target-specific evidence across observations. TrackVLA++~\cite{TrackVLAPlusPlus2025} encodes relative target positions and maintains identification memory, while ReferTrack~\cite{ReferTrack2026} retains previously selected boxes as target history. Such memories retain evidence from observed frames, providing a temporal reference for subsequent target identification and control. Our UniTWM uses target-centric representations to link current perception, target memory, and future amodal mask prediction of the same language-designated person.

\FloatBarrier
\section{Method}
\suppressfloats[t]
\label{sec:method}
\subsection{Architecture Overview}
Given a target instruction $\ell$ and RGB observations $\mathcal{O}_t=\{I_{t-k},\ldots,I_t\}$, UniTWM predicts a local tracking trajectory. Here, $k$ denotes the number of past frames excluding the current frame, and $h$ denotes the number of future frames to predict. The overall architecture, illustrated in Fig.~\ref{fig:framework}, couples a shared DiT~\cite{DiT2023} with a VLM policy through a MoT interface~\cite{MixtureOfTransformers2025,Motus2025}. The DiT jointly learns current person instance segmentation, language-guided target selection, and future RGB and amodal target mask prediction. Historical target representations provide temporal context to the VLM, while DiT future features are supplied to its decision tokens through the MoT interface. An action head maps the resulting decision representation to tracking waypoints. %

\begin{unitwmmethodfigure}
    \centering
    \includegraphics[width=\linewidth]{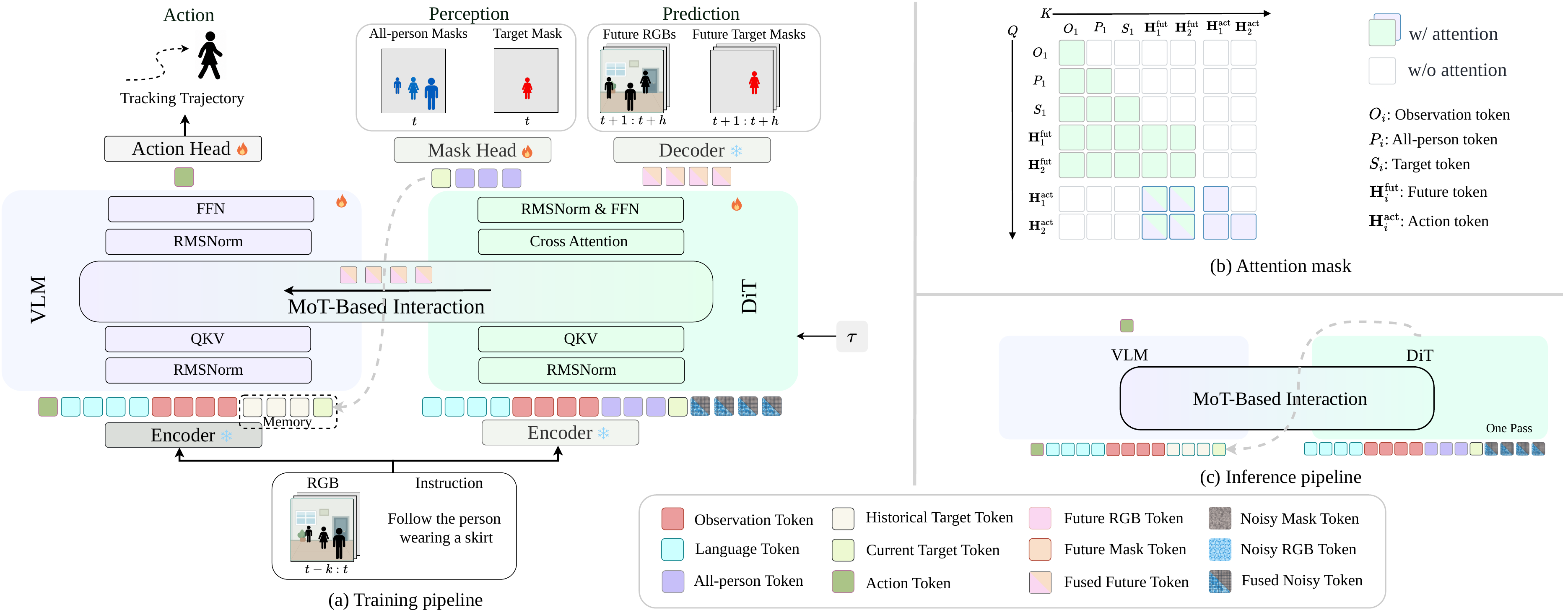}
    \caption{Overview of UniTWM. (a) Training pipeline: the shared DiT jointly learns current target perception and future RGB and amodal target mask prediction, while target memory and MoT-based interaction connect its representations to the VLM policy. (b) Attention mask illustrating the information flow among observation, target, future, and action tokens; colored and white cells indicate allowed and blocked attention, respectively. Colored cells use the VLM/DiT module colors. (c) Inference pipeline: a single DiT forward pass provides current target representations and predictive features for tracking, without decoding future RGB frames or masks.}
    \label{fig:framework}
\end{unitwmmethodfigure}

\subsection{Target-Centric World Modeling}
\label{sec:unified_modeling}
\begin{figure*}[t]
    \centering
    \includegraphics[width=\linewidth]{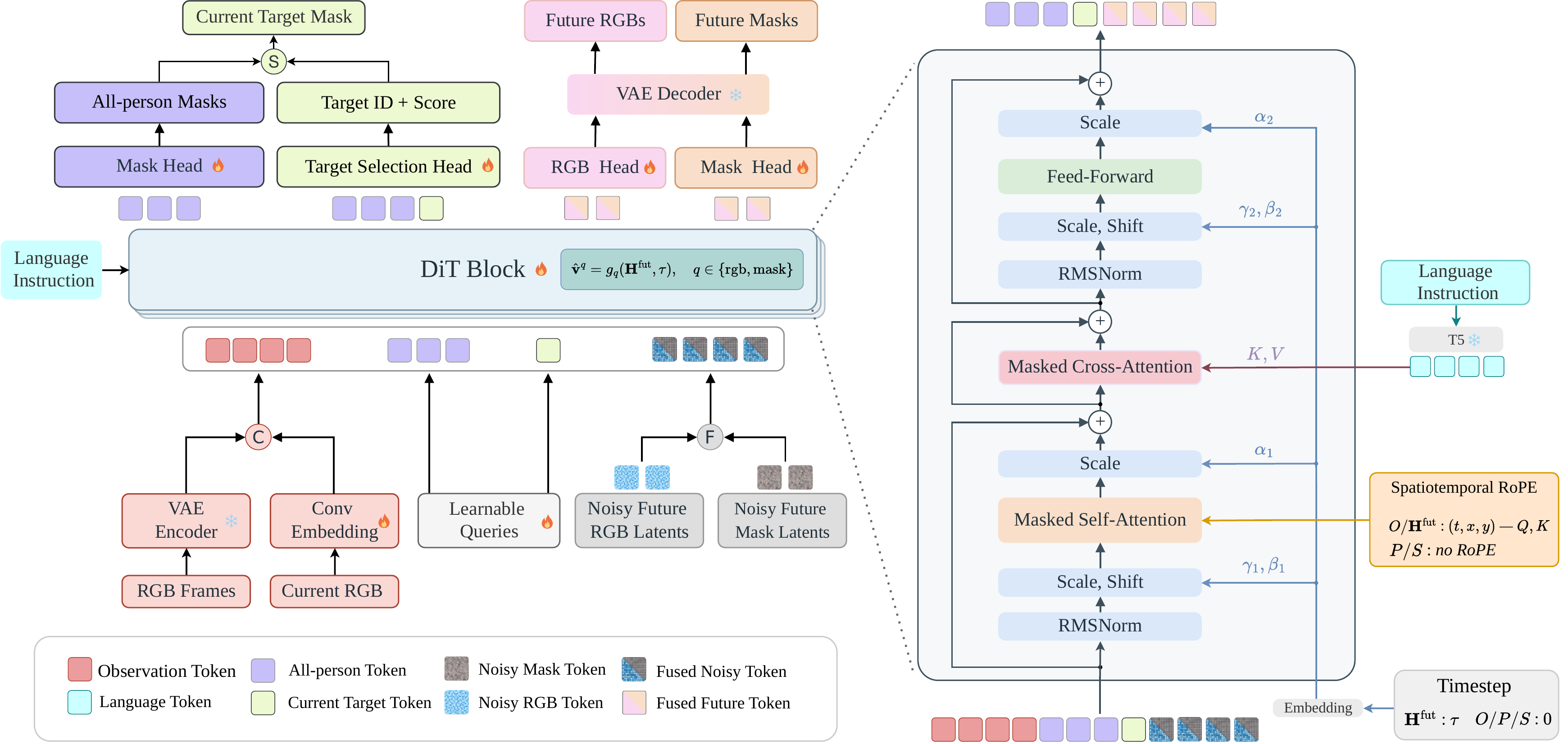}
    \caption{Shared DiT architecture for current target perception and future prediction. Observation tokens, learnable person and target-selection queries, and fused noisy future RGB and mask tokens are jointly processed with language conditioning. Separate heads predict current person masks and target selection, as well as future RGB and amodal mask latents. The enlarged block illustrates masked self- and cross-attention with timestep-conditioned modulation. C, F, and S denote concatenation, fusion, and mask selection, respectively.}
    \label{fig:detail}
\end{figure*}

As illustrated in Fig.~\ref{fig:detail}, we use a shared DiT backbone~\cite{DiT2023} based on LTX-Video~\cite{LTXVideo2024} to jointly model current target perception and future RGB and amodal target masks.

\paragraph{Unified spatiotemporal representation.}
A frozen VAE encodes the RGB observation window $\mathcal{O}_t$ into compact latent features, while a convolutional embedding extracts finer spatial features from the current RGB. These representations are concatenated into observation tokens $O$, followed by learnable person queries $P$ and a target-selection query $S$, as denoted in Fig.~\ref{fig:framework}(b). At noise level $\tau$, the future RGB latent $\mathbf{z}^{\mathrm{rgb}}_\tau$ and amodal target-mask latent $\mathbf{z}^{\mathrm{mask}}_\tau$ are separately projected into the DiT feature space and fused at corresponding spatiotemporal positions:
\begin{equation}
\mathbf{H}^{\mathrm{fut}}_0=\phi_{\mathrm{rgb}}(\mathbf{z}^{\mathrm{rgb}}_{\tau})+\phi_{\mathrm{mask}}(\mathbf{z}^{\mathrm{mask}}_{\tau})+\mathbf{E},
\label{eq:usm_future_fusion}
\end{equation}
where $\phi_{\mathrm{rgb}}$ and $\phi_{\mathrm{mask}}$ are modality-specific projections and $\mathbf{E}$ contains token-type and temporal embeddings. The resulting future tokens complete the input sequence processed by the shared DiT backbone.

\paragraph{Group-masked attention.}
As shown in Fig.~\ref{fig:framework}(b), masked self-attention follows the ordering of observations, person queries, the target query, and future tokens: each group attends to itself and preceding groups, with dense attention within each group. This group-level ordering keeps current outputs independent of future noise; it does not impose autoregressive ordering among future frames. Instruction features from a frozen T5 encoder~\cite{T52020} condition only the target query and future tokens through cross-attention. Spatiotemporal RoPE is applied to the queries and keys of observation and future tokens; person and target-selection queries use identity rotation. Observation tokens $O$, person queries $P$, and the target-selection query $S$ remain uncorrupted and use a fixed noise level of zero, while future tokens use $\tau$. These noise levels are distinct from physical frame times. The corresponding noise-level embeddings modulate RMSNorm outputs and residual branches.

\paragraph{Current target grounding.}
Following query-based mask prediction~\cite{Mask2Former2022}, a mask head maps person representations to mask embeddings, which interact with the current spatial features to produce candidate masks $\{\widehat{M}_{t,i}\}_{i=1}^{N}$. Person representations also predict person/no-object scores. A target selection head reads the target and person representations to predict scores over the $N$ candidates and a null category. The mask of the selected person candidate provides the current visible target mask $\widehat{M}_t$; selecting null yields an empty mask. We denote the final DiT hidden state of the target-selection query $S$ at time $t$ by $\mathbf{Z}_t^{\mathrm{tar}}$, which provides the current target representation for policy conditioning.

\paragraph{Structured visual foresight.}
The final future representations $\mathbf{H}^{\mathrm{fut}}$ feed separate RGB and mask heads that predict latent velocities under flow matching~\cite{FlowMatching2023}:
\begin{equation}
\widehat{\mathbf{v}}^{q}=g_q(\mathbf{H}^{\mathrm{fut}},\tau),\qquad q\in\{\mathrm{rgb},\mathrm{mask}\}.
\label{eq:usm_future_velocity}
\end{equation}
For future reconstruction, the two latent states are updated separately and decoded by the shared frozen VAE into future RGB frames and amodal target masks that include occluded target regions. Current target representations are retained in memory, while future hidden representations support policy decisions through the MoT interface in Sec.~\ref{sec:memory_foresight}.

\subsection{Coupling World Modeling with Policy}
\label{sec:memory_foresight}
The current target representation $\mathbf{Z}_t^{\mathrm{tar}}$ and future representations $\mathbf{H}^{\mathrm{fut}}$ from Sec.~\ref{sec:unified_modeling} provide complementary information for the tracking policy. We use Qwen3-4B~\cite{Qwen32025} as the language backbone of our VLM policy. RGB observations are encoded into visual tokens and projected into the language feature space, where they are processed jointly with the instruction specifying the tracking target.

\paragraph{Target memory.}
Motivated by target-specific temporal modeling in recent EVT policies~\cite{TrackVLAPlusPlus2025,ReferTrack2026}, we maintain a target memory comprising target-specific hidden representations up to the current time. At decision time $t$, the memory is defined as
\begin{equation}
\mathcal{M}_t=\{\mathbf{Z}_s^{\mathrm{tar}}\mid s\in\mathcal{I}_t,\ s\leq t\},
\label{eq:mf_target_memory}
\end{equation}
where $\mathcal{I}_t$ indexes the current and retained past observations, and $\mathbf{Z}_s^{\mathrm{tar}}$ denotes the final hidden state of the target-selection query, encoding the target-specific representation at time $s$. A lightweight target adapter projects these representations into the VLM feature space. The projected target representations are incorporated into the VLM's observation prefix, providing current and historical target context for action prediction.%

\paragraph{Foresight-conditioned decision making.}
As shown in Fig.~\ref{fig:framework}, the MoT interface supplies DiT future features to the VLM for action prediction. Following the principle of separate Transformer parameters with cross-model attention~\cite{MixtureOfTransformers2025,Motus2025}, we retain both models' native Transformer blocks and connect selected pairs of layers. The VLM incorporates the attention outputs through gated residuals, following the gated conditioning design of Flamingo~\cite{Flamingo2022}.

The observation prefix encodes the instruction, RGB observations, and current and historical target representations. DiT future representations, learned through joint RGB and target-mask prediction, are projected to keys and values for the VLM decision suffix. Decision-token queries jointly attend to the observation prefix, these future features, and causally available decision tokens, while prefix tokens attend only within the prefix.

At each interface, let $\mathbf{H}^{\mathrm{ctx}}$, $\mathbf{H}^{\mathrm{fut}}$, and $\mathbf{H}^{\mathrm{act}}$ denote the VLM observation-prefix, DiT future-token, and VLM decision-suffix representations, respectively. Model-specific normalization and projections map decision queries and source keys and values into a common attention space. We update the decision representations as
\begin{equation}
\begin{aligned}
\mathbf{A}^{\mathrm{act}} &= \operatorname{Attn}\!\left(\mathbf{Q}^{\mathrm{act}},\mathbf{K}^{\mathcal{S}},\mathbf{V}^{\mathcal{S}};\mathbf{B}^{\mathrm{act}}\right), \\
\widetilde{\mathbf{H}}^{\mathrm{act}} &= \mathbf{H}^{\mathrm{act}}+\tanh(g^{\mathrm{act}})\mathbf{A}^{\mathrm{act}}\mathbf{W}_{o}^{\mathrm{act}},
\end{aligned}
\label{eq:mf_gated_attention}
\end{equation}
where $\mathcal{S}=\{\mathrm{ctx},\mathrm{fut},\mathrm{act}\}$ specifies the source streams, $\mathbf{B}^{\mathrm{act}}$ encodes causal and validity constraints, $g^{\mathrm{act}}$ is a learnable gate controlling the attention update, and $\mathbf{W}_{o}^{\mathrm{act}}$ projects the result back to the VLM feature dimension. The multi-head attention jointly normalizes over the permitted keys concatenated from the source streams.

\paragraph{Tracking trajectory generation.}
Following waypoint-based EVT policies~\cite{TrackVLA2025,ReferTrack2026}, an action head decodes the final VLM decision representation $\mathbf{h}_t^{\mathrm{act}}$ into a local waypoint sequence,
\begin{equation}
\widehat{\mathcal{W}}_t=\{\hat{\mathbf{w}}_{t,i}\}_{i=1}^{H_a}=g_{\mathrm{act}}\!\left(\mathbf{h}_t^{\mathrm{act}}\right),
\label{eq:mf_tracking_waypoints}
\end{equation}
where $H_a$ denotes the number of waypoints in the planning horizon. After action prediction, the current target representation $\mathbf{Z}_t^{\mathrm{tar}}$ is added to the historical memory for subsequent decisions.
\begin{table*}[t]
\centering
\caption{Comparison on EVT-Bench~\cite{TrackVLA2025}. We report success rate (SR), tracking rate (TR), and collision rate (CR), all in percentages. Results are grouped by multi-view (four cameras) and single-view settings. \textbf{Bold} indicates the best results among single-view methods. $^{\dagger}$: uses an external detector or segmenter at inference; $^{*}$: co-trained on navigation tasks beyond EVT. Uni-NaVid results are from its official release. Dashes denote unreported results within each setting.}
\label{tab:evtbench_main}
\small
\setlength{\tabcolsep}{4pt}
\renewcommand{\arraystretch}{1.0}
\begin{tabular*}{\textwidth}{@{\extracolsep{\fill}}l*{9}{r}@{}}
\toprule
\multirow{2}{*}[-0.5ex]{Methods} & \multicolumn{3}{c}{STT} & \multicolumn{3}{c}{DT} & \multicolumn{3}{c}{AT} \\
\cmidrule(lr){2-4}\cmidrule(lr){5-7}\cmidrule(l){8-10}
& SR$\uparrow$ & TR$\uparrow$ & CR$\downarrow$ & SR$\uparrow$ & TR$\uparrow$ & CR$\downarrow$ & SR$\uparrow$ & TR$\uparrow$ & CR$\downarrow$ \\
\midrule
\multicolumn{10}{@{}l}{\textit{Multi-view methods}} \\
NavFoM$^{*}$~\cite{NavFoM2025} & 88.4 & 80.7 & -- & 62.0 & 67.9 & -- & -- & -- & -- \\
TrackVLA++~\cite{TrackVLAPlusPlus2025} & 90.9 & 82.7 & 1.5 & 74.0 & 73.7 & 3.5 & 55.9 & 63.8 & 15.1 \\
CoMaTrack$^{*}$~\cite{CoMaTrack2026} & 92.1 & 90.3 & 0.9 & 74.2 & 80.5 & 2.1 & 57.5 & 73.4 & 12.0 \\
\midrule
\multicolumn{10}{@{}l}{\textit{Single-view methods}} \\
EVT$^{\dagger}$~\cite{EmpoweringEVT2024} & 24.4 & 39.1 & 42.5 & 3.2 & 11.2 & 47.9 & 17.4 & 21.1 & 45.6 \\
IBVS$^{\dagger}$~\cite{IBVS2017} & 42.9 & 56.2 & 3.8 & 10.6 & 28.4 & 6.1 & 15.2 & 39.5 & \textbf{4.9} \\
Uni-NaVid$^{*}$~\cite{UniNaVid2025} & 53.3 & 67.2 & 12.6 & 31.9 & 50.1 & 21.3 & 15.8 & 41.5 & 26.5 \\
Qwen-RobotNav-8B$^{*}$~\cite{QwenRobotNav2026} & 78.6 & 89.7 & 5.7 & -- & -- & -- & -- & -- & -- \\
NavFoM$^{*}$~\cite{NavFoM2025} & 85.0 & 80.5 & -- & 61.4 & 68.2 & -- & -- & -- & -- \\
TrackVLA~\cite{TrackVLA2025} & 85.1 & 78.6 & 1.7 & 57.6 & 63.2 & 5.8 & 50.2 & 63.7 & 17.1 \\
TrackVLA++~\cite{TrackVLAPlusPlus2025} & 86.0 & 81.0 & 2.1 & 66.5 & 68.8 & \textbf{4.7} & 51.2 & 63.4 & 15.9 \\
VLingNav$^{*}$~\cite{VLingNav2026} & 88.4 & 81.2 & 2.1 & 67.6 & 73.5 & 5.5 & -- & -- & -- \\
ReferTrack$^{\dagger}$~\cite{ReferTrack2026} & 89.4 & 92.5 & \textbf{1.6} & 73.3 & 81.8 & 7.6 & 74.1 & 85.7 & 7.7 \\
\noalign{%
  \begingroup
  \color[HTML]{E3E3E3}%
  \hrule width \textwidth height \dimexpr\ht\strutbox+\dp\strutbox\relax
  \vskip-\dimexpr\ht\strutbox+\dp\strutbox\relax
  \endgroup
}
\textbf{UniTWM (Ours)} & \textbf{90.7} & \textbf{95.1} & 1.9 & \textbf{73.9} & \textbf{83.9} & 8.4 & \textbf{76.4} & \textbf{88.0} & 6.3 \\
\bottomrule
\end{tabular*}
\end{table*}

\subsection{Training and Inference}
\label{sec:training}

\paragraph{Stage I: World Modeling Pretraining.}
We first pretrain the shared DiT with explicit perceptual and predictive supervision to establish target-centric representations for subsequent policy learning. For current perception, we combine simulated frames from EVT-Bench~\cite{TrackVLA2025} with multi-person images constructed from captioned pedestrian crops in SYNTH-PEDES~\cite{PLIPSYNTHPEDES2024}. We first obtain foreground pseudo-masks through offline segmentation, then composite the pedestrians onto diverse backgrounds. Their visible masks are updated according to the compositing order, while descriptions remain associated with their source instances.

Hungarian matching associates predicted person queries with annotated instances~\cite{Mask2Former2022}. Matched masks are supervised with pixel-wise binary cross-entropy $\mathcal{L}_{\mathrm{BCE}}$ and Dice loss $\mathcal{L}_{\mathrm{Dice}}$. The person/no-object classification loss $\mathcal{L}_{\mathrm{cls}}$ supervises all queries, with unmatched queries labeled as no-object. The target selection loss $\mathcal{L}_{\mathrm{sel}}$ is the cross-entropy over the matched target index or the null category. The current-perception objective is
\begin{equation}
\begin{aligned}
\mathcal{L}_{\mathrm{current}}={}&
\lambda_{\mathrm{bce}}\mathcal{L}_{\mathrm{BCE}}
+\lambda_{\mathrm{dice}}\mathcal{L}_{\mathrm{Dice}}\\
&+\lambda_{\mathrm{cls}}\mathcal{L}_{\mathrm{cls}}
+\lambda_{\mathrm{sel}}\mathcal{L}_{\mathrm{sel}}.
\end{aligned}
\label{eq:train_current}
\end{equation}

Future prediction is trained on continuous simulation sequences containing $k$ past RGB frames, the current RGB frame, and $h$ future RGB frames with corresponding amodal target masks. The amodal annotations are rendered without external occluders, preserving the target pose and camera configuration of each corresponding RGB frame. For modality $q\in\mathcal{Q}=\{\mathrm{rgb},\mathrm{mask}\}$, let $\mathbf{z}_0^q$ denote the VAE encoding of the ground-truth future sequence. Following latent flow matching~\cite{FlowMatching2023}, we construct noisy inputs using independent Gaussian noise $\boldsymbol{\epsilon}_q\sim\mathcal{N}(\mathbf{0},\mathbf{I})$ and a shared noise level $\tau$:
\begin{equation}
\mathbf{z}_{\tau}^{q}=(1-\tau)\mathbf{z}_{0}^{q}+\tau\boldsymbol{\epsilon}_{q}.
\label{eq:train_flow_path}
\end{equation}
The two velocity heads are supervised by
\begin{equation}
\mathcal{L}_{\mathrm{future}}=
\mathbb{E}\!\left[
\sum_{q\in\mathcal{Q}}\lambda_q
\operatorname{MSE}\!\left(
\widehat{\mathbf{v}}^{q},
\boldsymbol{\epsilon}_q-\mathbf{z}_0^q
\right)\right].
\label{eq:train_future}
\end{equation}
The pretraining objective is $\mathcal{L}_{\mathrm{I}}=\mathcal{L}_{\mathrm{current}}+\mathcal{L}_{\mathrm{future}}$, with static images contributing only to $\mathcal{L}_{\mathrm{current}}$. We train the DiT and its task modules while keeping the VAE and T5 encoder frozen.

\paragraph{Stage II: Joint Policy Training.}
Initialized from Stage I, the DiT is jointly fine-tuned with the VLM policy, MoT interfaces, target adapter, and action head on expert tracking trajectories collected in simulation. This allows action supervision to adapt the DiT's perceptual and predictive representations to tracking decisions. The VAE and T5 encoder remain frozen. Future latents are initialized with Gaussian noise at $\tau=1$. We supervise waypoint prediction with
\begin{equation}
\mathcal{L}_{\mathrm{nav}}=\sum_{i=1}^{H_a}\operatorname{MSE}\!\left(\hat{\mathbf{w}}_{t,i},\mathbf{w}_{t,i}^{\mathrm{gt}}\right),
\label{eq:nav_loss}
\end{equation}
where $\mathbf{w}_{t,i}^{\mathrm{gt}}$ is the corresponding expert waypoint.

\paragraph{Inference.}
At each decision step, a single DiT forward pass produces the current target representation and future hidden representations. The current target representation joins the retained history in the VLM observation prefix, and the decision tokens read the future keys and values through the MoT interface to predict tracking waypoints, without decoding future RGB frames or masks.
\FloatBarrier

\section{Experiments}
\label{sec:experiments}
\subsection{Experimental Setup}
\paragraph{Datasets and Metrics.}
We evaluate UniTWM on EVT-Bench~\cite{TrackVLA2025} and Gym-UnrealCV~\cite{UnrealCV2017}. EVT-Bench covers Single-Target Tracking (STT), Distracted Tracking (DT), and Ambiguity Tracking (AT). Following its evaluation protocol, we report success rate (SR), tracking rate (TR), and collision rate (CR). For Gym-UnrealCV, we adopt the single-target and distractor settings of EVT~\cite{EmpoweringEVT2024}, reporting average episode length (EL; up to 500 steps) and SR. UniTWM uses a single forward-facing RGB camera. Baseline results are taken from published papers or official releases.
\paragraph{Implementation Details.}
We build the DiT on LTX-Video~\cite{LTXVideo2024} and use Qwen3-4B~\cite{Qwen32025} as the language backbone of the policy. The policy uses frozen DINOv3~\cite{DINOv32025} and SigLIP~\cite{SigLIP2023} visual encoders. RGB observations are processed at $192\times192$ resolution by the DiT and $384\times384$ by the policy visual encoders. The DiT observes $k=7$ past frames plus the current frame and predicts $h=8$ future frames, with a sampling interval of $0.1$\,s. The VLM policy uses up to 31 past RGB frames plus the current frame, together with the target instruction and corresponding target representations. Following NaVid~\cite{NaVid2024}, we retain fine-grained visual tokens for the current frame and compressed tokens for historical frames. We train both stages on eight NVIDIA H800 GPUs using AdamW with linear warm-up and cosine decay. The batch sizes are 64 and 256 for Stages I and II, respectively. We use learning rates of $2\times10^{-6}$ for the DiT and $2\times10^{-5}$ for the language backbone. For Gym-UnrealCV~\cite{UnrealCV2017,EmpoweringEVT2024}, we further fine-tune the policy on expert trajectories collected in the simulator. Further implementation details are provided in the supplementary material.

\subsection{Quantitative Comparison}
\begin{table}[t]
\centering
\caption{Comparison on Gym-UnrealCV~\cite{UnrealCV2017} under the evaluation settings of EVT~\cite{EmpoweringEVT2024}. EL denotes average episode length (up to 500 steps), and SR denotes success rate, reported as a percentage. Results are averaged over five single-target scenes and three distractor settings. \textbf{Bold} indicates the best results.}
\label{tab:gymunrealcv}
\small
\setlength{\tabcolsep}{3pt}
\renewcommand{\arraystretch}{1.0}
\begin{tabular*}{\columnwidth}{@{\extracolsep{\fill}}l*{4}{r}@{}}
\toprule
\multirow{2}{*}[-0.5ex]{Methods} & \multicolumn{2}{c}{Single Target} & \multicolumn{2}{c}{Distractor} \\
\cmidrule(lr){2-3}\cmidrule(l){4-5}
& EL$\uparrow$ & SR$\uparrow$ & EL$\uparrow$ & SR$\uparrow$ \\
\midrule
SARL~\cite{SARL2020} & 394 & 57 & 240 & 14 \\
AD-VAT~\cite{ADVAT2019} & 416 & 62 & 220 & 12 \\
AD-VAT+~\cite{ADVATPlus2021} & 454 & 76 & 224 & 12 \\
TS~\cite{DistractionRobustActiveTracking2021} & 474 & 86 & 371 & 48 \\
EVT~\cite{EmpoweringEVT2024} & 490 & 95 & 459 & 81 \\
\noalign{%
  \begingroup
  \color[HTML]{DADADA}%
  \hrule width \columnwidth height \dimexpr\ht\strutbox+\dp\strutbox\relax
  \vskip-\dimexpr\ht\strutbox+\dp\strutbox\relax
  \endgroup
}
\textbf{UniTWM (Ours)} & \textbf{498} & \textbf{99} & \textbf{474} & \textbf{89} \\
\bottomrule
\end{tabular*}
\end{table}
\begin{table}[t]
\centering
\caption{Ablation of target memory and future prediction. SR, TR, and CR are reported as percentages. \textbf{Bold} indicates the best results.}
\label{tab:evtbench_ablation}
\small
\setlength{\tabcolsep}{2.5pt}
\renewcommand{\arraystretch}{1.0}
\begin{tabular*}{\columnwidth}{@{\extracolsep{\fill}}cc*{6}{r}@{}}
\toprule
\multirow{2}{*}[-0.5ex]{\shortstack{Target\\memory}} & \multirow{2}{*}[-0.5ex]{\shortstack{Future\\prediction}} & \multicolumn{3}{c}{DT} & \multicolumn{3}{c}{AT} \\
\cmidrule(lr){3-5}\cmidrule(l){6-8}
& & SR$\uparrow$ & TR$\uparrow$ & CR$\downarrow$ & SR$\uparrow$ & TR$\uparrow$ & CR$\downarrow$ \\
\midrule
$\times$ & $\times$ & 63.1 & 77.8 & 10.7 & 60.6 & 74.4 & 10.6 \\
$\checkmark$ & $\times$ & 64.3 & 80.5 & 10.2 & 63.4 & 79.0 & 9.2 \\
$\times$ & $\checkmark$ & 73.2 & 82.8 & 8.9 & 71.0 & 84.7 & 6.8 \\
\noalign{%
  \begingroup
  \color[HTML]{E3E3E3}%
  \hrule width \columnwidth height \dimexpr\ht\strutbox+\dp\strutbox\relax
  \vskip-\dimexpr\ht\strutbox+\dp\strutbox\relax
  \endgroup
}
$\checkmark$ & $\checkmark$ & \textbf{73.9} & \textbf{83.9} & \textbf{8.4} & \textbf{76.4} & \textbf{88.0} & \textbf{6.3} \\
\bottomrule
\end{tabular*}
\end{table}
\paragraph{Results on EVT-Bench.}

As shown in Table~\ref{tab:evtbench_main}, UniTWM achieves the highest SR and TR among the compared single-view methods across all three tasks. Compared with ReferTrack~\cite{ReferTrack2026}, UniTWM improves SR by 1.3, 0.6, and 2.3 percentage points on STT, DT, and AT, respectively.
The largest gain occurs on AT, where UniTWM reaches 76.4\% SR and 88.0\% TR.
For collision rate, UniTWM reduces CR from 7.7\% to 6.3\% on AT, with small increases of 0.3 and 0.8 percentage points on STT and DT, respectively.
Following the target for longer may increase the chance of a collision, while EVT-Bench measures CR as the proportion of episodes ending in a collision with the target.
Using only a single forward-facing camera, UniTWM also exceeds the best SR among the listed multi-view methods by 18.9 percentage points on AT.
These results support the effectiveness of integrating current target perception with historical and predictive representations for tracking under ambiguity. UniTWM obtains these results without an external detector or segmenter at inference.\space{}
Fig.~\ref{fig:sim}(a) further illustrates accurate person instance segmentation and selection of the instructed target among distractors.

\paragraph{Results on Gym-UnrealCV.}
Table~\ref{tab:gymunrealcv} shows that UniTWM outperforms all listed baselines in both single-target and distractor settings. In single-target tracking, it achieves an EL of 498 steps and an SR of 99\%, approaching the 500-step episode limit. Compared with EVT~\cite{EmpoweringEVT2024}, this represents gains of 8 steps in EL and 4 percentage points in SR. In the distractor setting, UniTWM improves EL from 459 to 474 steps and SR from 81\% to 89\%. The larger SR gain highlights improved robustness to distractors.

\subsection{Ablation Study}

\begin{table}[t]
\centering
\caption{Ablation of world-model prediction modalities. Current target perception and historical target memory are kept unchanged. SR, TR, and CR are reported as percentages. \textbf{Bold} indicates the best results.}
\label{tab:prediction_modality}
\small
\setlength{\tabcolsep}{2pt}
\renewcommand{\arraystretch}{1.0}
\begin{tabular*}{\columnwidth}{@{\extracolsep{\fill}}l*{6}{r}@{}}
\toprule
\multirow{2}{*}[-0.5ex]{Prediction} & \multicolumn{3}{c}{DT} & \multicolumn{3}{c}{AT} \\
\cmidrule(lr){2-4}\cmidrule(l){5-7}
& SR$\uparrow$ & TR$\uparrow$ & CR$\downarrow$ & SR$\uparrow$ & TR$\uparrow$ & CR$\downarrow$ \\
\midrule
None &64.3 &80.5 &10.2 &63.4 &79.0 &9.2 \\
RGB only &68.2 &79.5 &9.9 &67.1 &80.2 &9.6 \\
Mask only &71.9 &82.3 &8.6 &74.1 &87.6 &6.6 \\
\noalign{%
  \begingroup
  \color[HTML]{E3E3E3}%
  \hrule width \columnwidth height \dimexpr\ht\strutbox+\dp\strutbox\relax
  \vskip-\dimexpr\ht\strutbox+\dp\strutbox\relax
  \endgroup
}
RGB + Mask &\textbf{73.9} & \textbf{83.9} & \textbf{8.4} & \textbf{76.4} & \textbf{88.0} & \textbf{6.3} \\
\bottomrule
\end{tabular*}
\end{table}
\begin{figure}[t]
    \centering
    \includegraphics[width=\linewidth]{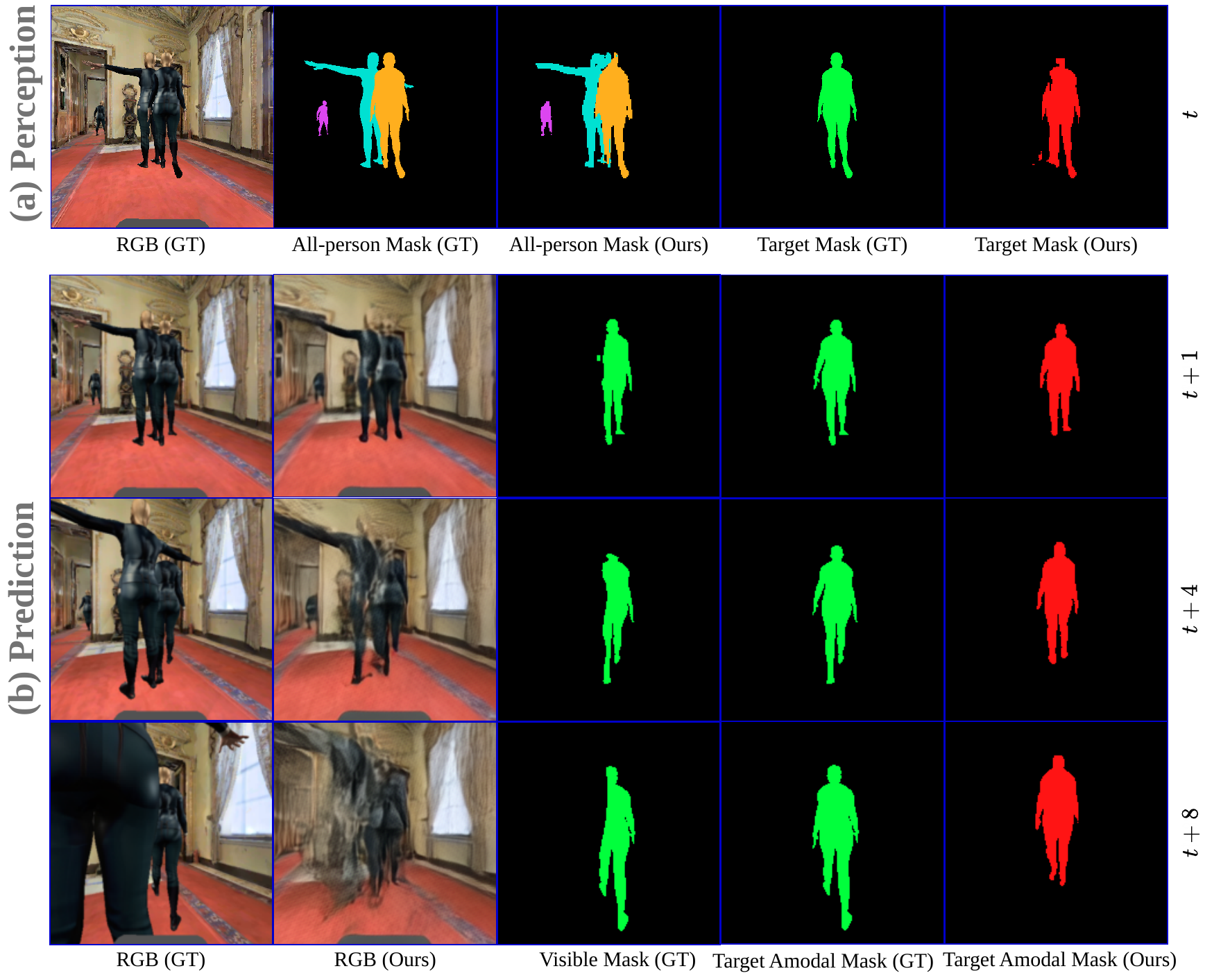}
    \caption{Qualitative results of UniTWM on EVT-Bench. (a) Person instance segmentation and language-guided target selection at the current time $t$. (b) Future RGB frame and amodal target mask predictions at $t+1$, $t+4$, and $t+8$.}
    \label{fig:sim}
\end{figure}
\paragraph{Target Memory and Future Prediction.}
Table~\ref{tab:evtbench_ablation} examines target memory and future prediction. All variants are initialized from the same Stage~I checkpoint; disabling future prediction blocks the VLM's access to DiT future keys and values during both Stage~II training and inference. Compared with the baseline without either component, memory alone improves SR by 1.2 and 2.8 percentage points on DT and AT, respectively, while prediction alone yields larger gains of 10.1 and 10.4 percentage points. Combining both further improves SR on AT from 71.0\% to 76.4\% and achieves the best SR, TR, and CR on both tasks, supporting their complementary benefits.
\paragraph{Prediction Modalities.}
Table~\ref{tab:prediction_modality} compares prediction modalities against a no-prediction baseline, with current target perception and historical target memory unchanged. Relative to this baseline, RGB-only prediction improves SR by 3.9 and 3.7 percentage points on DT and AT, respectively, whereas mask-only prediction yields substantially larger gains of 7.6 and 10.7 points. As shown in Fig.~\ref{fig:sim}(b), RGB predictions become increasingly distorted at longer horizons, while amodal masks retain the target's approximate location and shape. These results suggest that target-centric spatial forecasting provides more task-relevant cues for tracking than appearance prediction alone. Joint prediction further improves performance, indicating complementary benefits from RGB context.
\begin{table}[t]
\centering
\caption{Ablation of amodal mask prediction in the mask-only setting. Current target perception and historical target memory are kept unchanged. SR, TR, and CR are reported as percentages. \textbf{Bold} indicates the best results.}
\label{tab:occlusion_completion}
\small
\setlength{\tabcolsep}{2pt}
\renewcommand{\arraystretch}{1.0}
\begin{tabular*}{\columnwidth}{@{\extracolsep{\fill}}l*{6}{r}@{}}
\toprule
\multirow{2}{*}[-0.5ex]{Completion} & \multicolumn{3}{c}{DT} & \multicolumn{3}{c}{AT} \\
\cmidrule(lr){2-4}\cmidrule(l){5-7}
& SR$\uparrow$ & TR$\uparrow$ & CR$\downarrow$ & SR$\uparrow$ & TR$\uparrow$ & CR$\downarrow$ \\
\midrule
Disabled &70.1 &80.2 &8.7 &73.4 &85.2 & \textbf{6.6} \\
\noalign{%
  \begingroup
  \color[HTML]{E3E3E3}%
  \hrule width \columnwidth height \dimexpr\ht\strutbox+\dp\strutbox\relax
  \vskip-\dimexpr\ht\strutbox+\dp\strutbox\relax
  \endgroup
}
Enabled  &\textbf{71.9} &\textbf{82.3} &\textbf{8.6} &\textbf{74.1} &\textbf{87.6} & \textbf{6.6} \\
\bottomrule
\end{tabular*}
\end{table}

\begin{table}[t]
\centering
\caption{Effect of the number of DiT forward passes per action decision. SR, TR, and CR are reported as percentages. \textbf{Bold} indicates the best results.}
\label{tab:dit_inference_passes}
\small
\setlength{\tabcolsep}{1.5pt}
\renewcommand{\arraystretch}{1.0}
\begin{tabular*}{\columnwidth}{@{\extracolsep{\fill}}c*{8}{r}@{}}
\toprule
\multirow{2}{*}[-0.5ex]{Passes} & \multicolumn{3}{c}{DT} & \multicolumn{3}{c}{AT} & \multicolumn{2}{c}{Latency (ms)$\downarrow$} \\
\cmidrule(lr){2-4}\cmidrule(lr){5-7}\cmidrule(l){8-9}
& SR$\uparrow$ & TR$\uparrow$ & CR$\downarrow$ & SR$\uparrow$ & TR$\uparrow$ & CR$\downarrow$ & DiT & Total \\
\midrule
5 &73.2 &83.2 &8.5 &75.6 &87.5 &\textbf{6.1} &171.7 &277.3 \\
\noalign{%
  \begingroup
  \color[HTML]{E3E3E3}%
  \hrule width \columnwidth height \dimexpr\ht\strutbox+\dp\strutbox\relax
  \vskip-\dimexpr\ht\strutbox+\dp\strutbox\relax
  \endgroup
}
1 &\textbf{73.9} &\textbf{83.9} &\textbf{8.4} &\textbf{76.4} &\textbf{88.0} &6.3 &\textbf{35.8} &\textbf{140.9} \\
\bottomrule
\end{tabular*}
\end{table}
\paragraph{Amodal Mask Prediction.}
Table~\ref{tab:occlusion_completion} isolates the effect of amodal completion in the mask-only setting. Enabling completion improves SR by 1.8 and 0.7 percentage points on DT and AT, respectively, and increases TR by 2.1 and 2.4 points. The full model's predictions in Fig.~\ref{fig:sim}(b) further illustrate this capability: amodal masks capture the target's full-body extent, including occluded regions, providing spatial foresight beyond direct visibility.
\paragraph{Number of DiT Forward Passes.}
Table~\ref{tab:dit_inference_passes} compares one and five DiT passes per action decision. A single pass reduces DiT latency from 171.7 to 35.8\,ms and total latency from 277.3 to 140.9\,ms, while achieving slightly higher SR and TR on both tasks. This yields a $4.8\times$ DiT speedup and a 49.2\% reduction in total latency. These results support our video DiT design: one pass provides effective predictive representations for tracking, while further denoising adds latency without improving tracking performance.%

\subsection{Real-World Evaluation}
\begin{figure}[t]
    \centering
    \includegraphics[width=\linewidth]{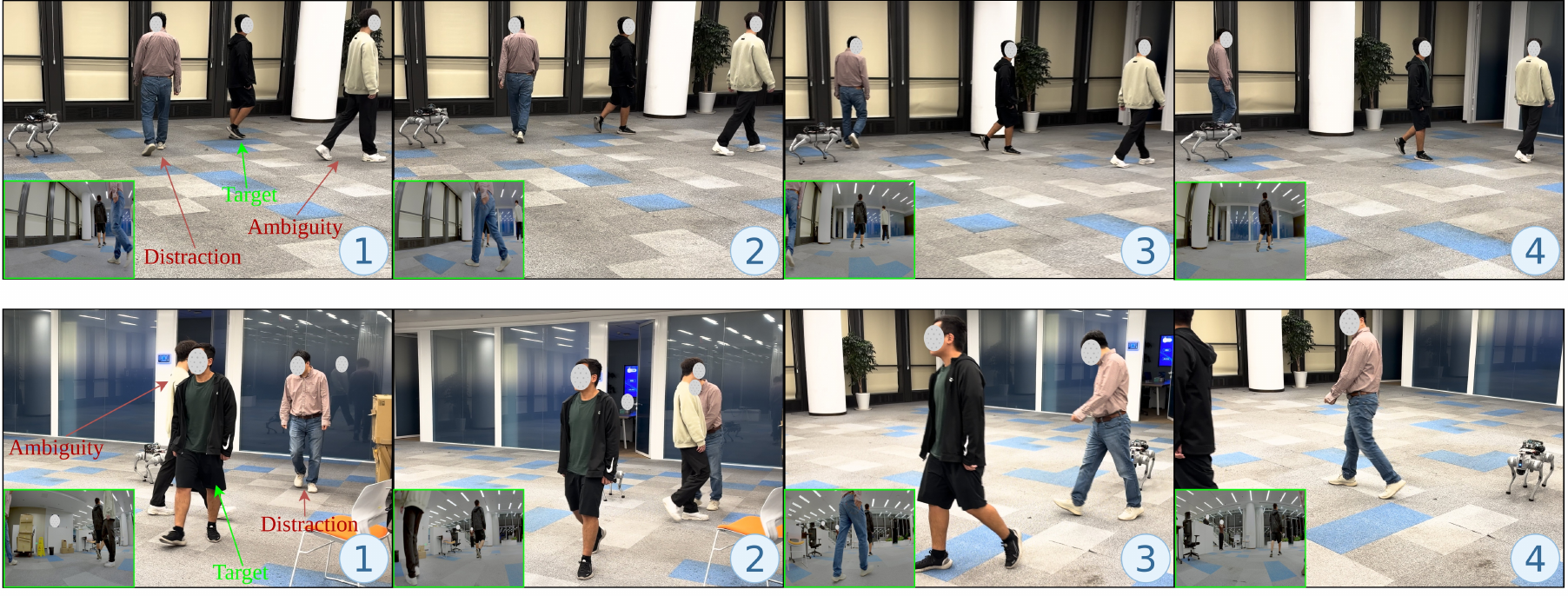}
    \caption{Real-world tracking with UniTWM in the presence of distractors and target ambiguity. The instruction is ``Follow the person wearing a black jacket.'' Each row shows four snapshots from one continuous tracking sequence. Insets show the robot's egocentric view.}
    \label{fig:real}
\end{figure}

We deploy UniTWM on a Unitree Go2 quadruped with inference on a remote server, without training or fine-tuning on real-world tracking data. The indoor evaluation involves tracking the instructed person among multiple distractors. As shown in Fig.~\ref{fig:real}, UniTWM follows the designated target stably despite frequent distractor crossings and intermittent occlusions. These results support the effectiveness of integrating current target perception, historical target memory, and predictive representations to maintain target identity and tracking continuity under visual interference.

\FloatBarrier
\section{Conclusion}
\label{sec:conclusion}
We present UniTWM, a unified target-centric world modeling framework for language-guided embodied visual tracking. A shared DiT jointly learns current person segmentation, target selection, and future RGB and amodal target mask prediction. Target memory and a MoT interface connect historical and predictive representations with a VLM policy, enabling action prediction with a single DiT forward pass. Our experiments validate the effectiveness of UniTWM and its key components.

\clearpage
\phantomsection
\pdfbookmark[0]{Supplementary Material}{supplementary}
\begin{center}
  {\Large\bfseries\paperTitle\par}
  \vspace{0.5em}
  {\large Supplementary Material\par}
\end{center}
\vspace{1em}
\appendix
\renewcommand{\theHfigure}{supp.\arabic{figure}}
\renewcommand{\theHtable}{supp.\arabic{table}}
\renewcommand{\theHequation}{supp.\arabic{equation}}

\setcounter{figure}{0}
\setcounter{table}{0}
\setcounter{equation}{0}
\renewcommand{\thefigure}{S\arabic{figure}}
\renewcommand{\thetable}{S\arabic{table}}
\renewcommand{\theequation}{S\arabic{equation}}

\section{Implementation Details}
\label{sec:supp_implementation}
\subsection{Target-Centric World Modeling}
\label{sec:supp_world_modeling}
\paragraph{Token Construction.}
We construct observation tokens by concatenating framewise VAE latents projected into the DiT feature space with current-frame spatial embeddings obtained using an $8\times8$ convolution with stride 8. The backbone's RGB input projection is shared between observed and future RGB latents, while future mask latents use a separate projection. Projected future RGB and mask features are added at corresponding spatiotemporal positions. We use 16 learnable person queries and one target-selection query, with learned embeddings distinguishing the four token groups. Visual tokens additionally receive temporal embeddings based on timestamps relative to the current frame.

\paragraph{Group-Masked Attention.}
We implement the group mask by partitioning the query sequence and restricting each group's keys and values to the permitted token groups. The query, key, and value projections are shared across groups, and the attention outputs are concatenated in sequence order before the gated residual update. Validity masks prevent attention to padded history tokens in self-attention and padded instruction tokens in cross-attention. Language cross-attention is evaluated only for the target-selection and future groups.

\paragraph{Current Perception and Future Features.}
The mask head projects person-query states and current-frame spatial features into a common embedding space, computes their dot products, and bilinearly upsamples the resulting logits to the input resolution. The selection head scores each candidate using the projected person and target-query states and their element-wise product. A separate null branch combines the target-query state with pooled observation features. We retain the final normalized target-query state as $\mathbf{Z}_t^{\mathrm{tar}}$ and extract future-token states after DiT blocks 7, 14, 21, and 28 for the four MoT interfaces. Future RGB frames and amodal target masks are defined on the camera image plane at each future time, with the supervised sequences reflecting both target motion and robot ego-motion through changes in viewpoint, scale, and occlusion. Conditioned on the RGB observation history and target instruction, the future branch uses relative-motion cues to learn visual continuations under the tracking behaviors represented in the training data, without taking candidate future actions as input. Its hidden representations provide predictive context for waypoint generation rather than simulate alternative action outcomes, and are recomputed as new observations arrive in the closed-loop pipeline (Sec.~\ref{sec:supp_inference_pipeline}). Algorithm~\ref{alg:unitwm_world_model} summarizes the complete procedure.

\begin{algorithm}[H]
\caption{Target-Centric World Modeling}
\label{alg:unitwm_world_model}
\begin{algorithmic}[1]
\Require RGB observations $O_t$, instruction $\ell$
\Ensure Current target mask $\widehat{M}_t$, target representation $Z_t^{\mathrm{tar}}$, future representations $\mathbf{H}_t^{\mathrm{fut}}$

\State $\mathbf{O}_t \gets \operatorname{EncodeObs}(O_t)$
\State $\mathbf{P}_t,\mathbf{S}_t \gets \operatorname{LearnableQueries}()$
\State $z_\tau^q \sim \mathcal{N}(0,\mathbf{I})$, $q\in\{\mathrm{rgb},\mathrm{mask}\}$, $\tau=1$
\State $\mathbf{F}_t \gets \phi_{\mathrm{rgb}}(z_\tau^{\mathrm{rgb}})+\phi_{\mathrm{mask}}(z_\tau^{\mathrm{mask}})+\mathbf{E}$
\State $\mathbf{X}_t \gets [\mathbf{O}_t;\mathbf{P}_t;\mathbf{S}_t;\mathbf{F}_t]$
\State $\boldsymbol{\tau}_{O,P,S}\gets 0$, $\boldsymbol{\tau}_{F}\gets\tau$
\State $\mathbf{B}_{\mathrm{DiT}}[i,j]\gets \mathbb{I}[j\leq i]$ \Comment{$i,j\in\{O,P,S,F\}$}
\State $\mathbf{H}_t\gets\operatorname{DiT}(\mathbf{X}_t,\boldsymbol{\tau},\mathbf{B}_{\mathrm{DiT}},\operatorname{T5}(\ell)_{S,F})$

\State $\{\widehat{M}_t^i\}_{i=1}^{N}\gets \operatorname{MaskHead}(\mathbf{H}_t^P,\mathbf{O}_t^{\mathrm{spatial}})$
\State $\mathbf{r}_t\gets \operatorname{TargetSelectionHead}(\mathbf{H}_t^S,\mathbf{H}_t^P)$
\State $i_t\gets\operatorname{Select}(\mathbf{r}_t)$

\If{$i_t=\varnothing$}
    \State $\widehat{M}_t\gets\varnothing$
\Else
    \State $\widehat{M}_t\gets\widehat{M}_t^{i_t}$
\EndIf

\State $Z_t^{\mathrm{tar}}\gets \operatorname{FinalState}(\mathbf{H}_t^S)$
\State $\mathbf{H}_t^{\mathrm{fut}}\gets \operatorname{ExtractFuture}(\mathbf{H}_t)$
\State \Return $\widehat{M}_t, Z_t^{\mathrm{tar}},\mathbf{H}_t^{\mathrm{fut}}$
\end{algorithmic}
\end{algorithm}

\subsection{Foresight-Conditioned Policy Inference}
\label{sec:supp_policy_inference}

\paragraph{Observation Prefix and Target Memory.}
Features from the frozen DINOv3 and SigLIP encoders are spatially aligned and concatenated along the channel dimension, then pooled to four visual tokens per historical observation and 64 for the current frame. The visual projector and target adapter each comprise LayerNorm followed by a two-layer MLP with GELU activation, mapping their respective inputs into the VLM hidden space. For each observation, a token encoding time relative to the current frame precedes the projected visual and target tokens. These observation groups are ordered chronologically and followed by instruction tokens, with validity masks excluding padded history entries.

\paragraph{MoT-based Interaction.}
Four MoT interfaces connect layers at corresponding relative depths of the DiT and VLM. Each interface uses eight attention heads with a head dimension of 128. Separate normalization and projection layers map the prefix, future, and decision representations into a common attention space. Decision queries jointly attend to the concatenated keys and values from these streams, subject to validity masks and causal masking over decision tokens. The attention output is projected back to the VLM hidden dimension and applied only to the decision representation through a gated residual connection, whose scalar gate parameter is initialized to zero and passed through $\tanh$.

\paragraph{Tracking Trajectory Generation.}
We append a learnable decision token to the observation prefix and decode its final normalized state using a three-layer MLP with GELU activations. The head jointly predicts eight local waypoints, each comprising a planar position and yaw angle. Outputs are passed through $\tanh$ and rescaled separately for each component. After prediction, the current target representation and pooled RGB features are cached with their timestamp for subsequent decisions. Together, Algorithms~\ref{alg:unitwm_world_model} and~\ref{alg:unitwm_policy} summarize the complete inference procedure, which requires a single shared DiT forward pass per decision.

\begin{algorithm}[H]
\caption{Foresight-Conditioned Policy Inference}
\label{alg:unitwm_policy}
\begin{algorithmic}[1]
\Require RGB observations $O_t$, instruction $\ell$, historical target memory $\mathcal{M}_{t-1}$, and $\mathbf{Z}_t^{\mathrm{tar}}$
\Require DiT future features $\{\mathbf{H}_{t,d}^{\mathrm{fut}}\}_{d\in\{7,14,21,28\}}$
\Ensure Waypoints $\widehat{\mathcal{W}}_t$, updated memory $\mathcal{M}_t$

\State $\mathbf{T}_t\gets\operatorname{Adapter}(\mathcal{M}_{t-1}\cup\{\mathbf{Z}_t^{\mathrm{tar}}\})$
\State $\mathbf{H}_t^{\mathrm{ctx}}\gets\operatorname{Prefix}(\operatorname{RGBTokens}(O_t),\ell,\mathbf{T}_t)$
\State $\mathbf{H}_t^{\mathrm{act}}\gets\operatorname{InitDecisionTokens}()$

\For{each VLM layer $j$ in order}
    \State $(\mathbf{H}_t^{\mathrm{ctx}},\mathbf{H}_t^{\mathrm{act}})\gets\operatorname{VLMBlock}_j(\mathbf{H}_t^{\mathrm{ctx}},\mathbf{H}_t^{\mathrm{act}})$
    \If{layer $j$ is paired with DiT layer $d$}
        \State $\mathbf{H}_t^{\mathrm{fut}}\gets\mathbf{H}_{t,d}^{\mathrm{fut}}$
        \State $\mathbf{Q}_t^{\mathrm{act}}\gets\operatorname{Proj}_{Q,j}(\mathbf{H}_t^{\mathrm{act}})$
        \For{$s\in\{\mathrm{ctx},\mathrm{fut},\mathrm{act}\}$}
            \State $(\mathbf{K}_t^s,\mathbf{V}_t^s)\gets\operatorname{Proj}_{KV,j}^{s}(\mathbf{H}_t^s)$
        \EndFor
        \State $\mathbf{K}_t\gets[\mathbf{K}_t^{\mathrm{ctx}};\mathbf{K}_t^{\mathrm{fut}};\mathbf{K}_t^{\mathrm{act}}]$
        \State $\mathbf{V}_t\gets[\mathbf{V}_t^{\mathrm{ctx}};\mathbf{V}_t^{\mathrm{fut}};\mathbf{V}_t^{\mathrm{act}}]$
        \State $\mathbf{A}_t^{\mathrm{act}}\gets\operatorname{Attn}(\mathbf{Q}_t^{\mathrm{act}},\mathbf{K}_t,\mathbf{V}_t;\mathbf{B}^{\mathrm{act}})$
        \State $\mathbf{H}_t^{\mathrm{act}}\gets\mathbf{H}_t^{\mathrm{act}}+\tanh(g_j^{\mathrm{act}})\mathbf{A}_t^{\mathrm{act}}\mathbf{W}_{o,j}^{\mathrm{act}}$
    \EndIf
\EndFor

\State $\mathbf{h}_t^{\mathrm{act}}\gets\operatorname{FinalNorm}(\mathbf{H}_t^{\mathrm{act}})$
\State $\widehat{\mathcal{W}}_t\gets g_{\mathrm{act}}(\mathbf{h}_t^{\mathrm{act}})$
\State $\mathcal{M}_t\gets\mathcal{M}_{t-1}\cup\{\mathbf{Z}_t^{\mathrm{tar}}\}$
\State \Return $\widehat{\mathcal{W}}_t,\mathcal{M}_t$
\end{algorithmic}
\end{algorithm}

\begin{table}[t]
\centering
\caption{Key training and input configurations. Observation windows are reported as past + current frames.}
\label{tab:supp_config}
\small
\setlength{\tabcolsep}{4pt}
\begin{tabular*}{\columnwidth}{@{}l@{\extracolsep{\fill}}r@{}}
\toprule
Setting & Value \\
\midrule
Global batch size (Stage I / II) & 64 / 256 \\
DiT learning rate & $2\times10^{-6}$ \\
\midrule
\multicolumn{2}{@{}l}{\textit{Stage II optimization}} \\
Language backbone learning rate & $2\times10^{-5}$ \\
Learning rate (other modules) & $2\times10^{-4}$ \\
Optimizer updates / warm-up steps & 20,000 / 300 \\
Weight decay & 0.01 \\
Maximum gradient norm & 1.0 \\
\midrule
\multicolumn{2}{@{}l}{\textit{Input and temporal settings}} \\
Input resolution (DiT / policy) & $192\times192$ / $384\times384$ \\
DiT observation window & $7+1$ \\
Policy observation window & Up to $31+1$ \\
Future prediction horizon & 8 frames \\
Temporal sampling interval & 0.1 s \\
\bottomrule
\end{tabular*}
\end{table}

\subsection{Experimental Settings}
\label{sec:supp_training}

\paragraph{Training Setup.}
Stage I trains the world model with the perception and prediction losses in Eqs.~(6) and~(8) of the main paper. Stage II jointly trains the pretrained world model and VLM policy on simulated expert trajectories using only waypoint MSE (Eq.~(9)). The DiT remains trainable, allowing waypoint supervision to adapt its current-target and predictive representations to tracking decisions.

The VAE and T5 remain frozen throughout, as do DINOv3 and SigLIP in Stage II. Both stages use AdamW with linear warm-up and cosine decay on eight H800 GPUs; Stage II also uses BF16 mixed precision, fully sharded data parallelism (FSDP), and gradient accumulation.

For Table~3 of the main paper, variants share a Stage I checkpoint and undergo separate Stage II training. During training and inference, disabling memory removes only historical target representations, while disabling future features excludes their keys and values from all MoT interfaces.

For Table~4, each predictive variant undergoes both training stages with its selected future modalities. Only active modalities contribute to future tokens and Stage I prediction supervision; current inputs, perception tasks, memory, backbone dimensions, token grid, and policy interfaces remain unchanged. The \emph{None} baseline reuses Table~3's memory-enabled, future-disabled variant, retaining prediction pretraining.

For Table~5, the amodal Mask-only model is compared with a counterpart using visible future masks during Stage I. Both retain visible masks for current perception and follow the same Stage II protocol. Each ablation matches data splits, batch sizes, optimizer settings, and update budgets.

\paragraph{Input and Temporal Settings.}
The DiT and policy histories end at the same current frame, with a shorter observation window for world modeling and a longer history for policy conditioning. Historical target representations are retained within the policy observation window and aligned with their corresponding RGB features and timestamps. Both histories use the same sampling interval, and the eight-frame future prediction horizon covers $0.8$\,s. At the beginning of each sequence, historical target memory is reset, and unavailable history entries are padded and masked out. Table~\ref{tab:supp_config} summarizes the optimization parameters, input resolutions, and temporal settings.

\paragraph{Inference Settings.}
The one- and five-pass configurations in Table~6 of the main paper use the same Stage II checkpoint without additional training or adaptation. Both initialize future latents with Gaussian noise at $\tau=1$. The single-pass configuration reads future hidden representations from the selected DiT layers after one forward pass; the five-pass configuration performs five denoising steps and reads the same layers during the fifth and final forward pass. Both supply hidden representations directly to the policy without decoding future RGB frames or masks. Preprocessing, observation-history and target-memory settings, and action execution remain identical across the two configurations.

\section{Data Construction}
\label{sec:supp_data}

\subsection{Training Data Sources}
\label{sec:supp_data_sources}

\paragraph{EVT-Bench.}
EVT-Bench~\cite{TrackVLA2025} is a benchmark for language-guided embodied visual tracking built on Habitat 3.0. It combines reconstructed indoor scenes with animated humanoid avatars and target descriptions. The benchmark comprises Single-Target Tracking (STT), Distracted Tracking (DT), and Ambiguity Tracking (AT), covering basic following, appearance-based target discrimination, and tracking among visually identical distractors under ambiguous instructions.

\paragraph{Gym-UnrealCV.}
Gym-UnrealCV~\cite{UnrealCV2017} is a visual reinforcement learning platform that integrates Unreal Engine environments with the OpenAI Gym interface through UnrealCV. It provides interactive indoor and outdoor environments for active visual tracking, including single-target scenarios and scenes with distractors.

\paragraph{SYNTH-PEDES.}
SYNTH-PEDES~\cite{PLIPSYNTHPEDES2024} is a large-scale pedestrian image--text dataset introduced for person representation learning. It pairs person images with automatically generated textual descriptions and attribute annotations covering appearance details such as clothing types and colors. Each image is associated with multiple descriptions, providing varied linguistic expressions of the depicted person's appearance.

\subsection{Ground-Truth Mask Construction}
\label{sec:supp_mask_gt}

\paragraph{Perception Data.}
We construct current-perception annotations from the retained tracking episodes in EVT-Bench. For each RGB frame, visible person-instance masks are extracted from the synchronized panoptic rendering of the complete scene. Each person is assigned a distinct rendering ID, allowing the target and distractors to be annotated separately even when they share the same appearance. The target identity recorded in the episode metadata associates the language instruction with the corresponding person instance, providing target-selection supervision. These masks preserve scene occlusions and describe the visible regions of each person. We select the last four observed frames of each prediction window for current-perception supervision, with the RGB history for each selected frame ending at that frame. We collect approximately 0.6M training samples for current perception.

We use offline segmentation to extract pedestrian foregrounds and pseudo-masks from SYNTH-PEDES, then composite the foregrounds onto diverse backgrounds. Each foreground and its mask undergo the same spatial transformation. Visible instance masks are obtained by removing regions occluded by pedestrians placed later in the compositing order. Each description remains associated with its source instance, providing the corresponding target-selection label. These static samples supervise current person segmentation and language-guided target selection.

\paragraph{Future Prediction Data.}
We construct paired RGB and amodal target mask sequences by replaying the retained expert tracking episodes in EVT-Bench. Robot-view RGB frames are recorded at $0.1$\,s intervals from the complete simulated scene, preserving the environment, distractors, and naturally occurring occlusions. At each sampled state, we render the designated target in an auxiliary Habitat-Sim scene containing only the same person asset. The auxiliary scene reproduces the target's world pose and joint configuration, together with the source camera's pose, resolution, and field of view. This produces the target's projected silhouette with external occluders removed, while preserving its alignment with the corresponding RGB frame. Visible target pixels are incorporated into the rendered mask to maintain consistency between visible and amodal annotations. Both renderings use the same simulation state, and the camera configuration is updated along the robot trajectory.

RGB frames and binary masks are resized to $192\times192$ using bilinear and nearest-neighbor interpolation, respectively. We construct windows with an eight-frame stride, pairing eight observed RGB frames and the target instruction with the following eight RGB frames and amodal target masks. Only temporally complete windows are retained, and each window inherits the training or testing split of its source episode. We construct approximately 0.16M training windows for future prediction.

\subsection{Expert Tracking Trajectory Collection}
\label{sec:supp_expert_trajectories}

\paragraph{EVT-Bench.}
We collect expert demonstrations from the official training episodes of EVT-Bench, covering STT, DT, and AT. A rule-based expert accesses the robot and designated target poses from the simulator and replans a shortest navigable path on the scene NavMesh at each decision step. A feedback controller generates linear and angular velocity commands with a nominal following distance of $1.2$\,m. The target identity remains fixed throughout each episode. We retain successful tracking episodes and discard rollouts terminated by target collision or loss.

RGB observations and expert controls are recorded at $0.1$\,s intervals, with each observation captured before the corresponding action is executed. Subsequent expert commands are integrated in the robot's current local frame to construct eight reference waypoints $(x,y,\theta)$. These waypoints are paired with the target instruction and observation history for policy supervision. Navigation demonstrations are split at the episode level. We obtain approximately 1.25M training samples across the three tasks.

\paragraph{Gym-UnrealCV.}
We collect additional expert tracking demonstrations in Gym-UnrealCV for policy adaptation. Each decision record associates robot-view RGB observations and the target instruction with robot states, simulation timestamps, expert controls, and the commands actually executed.

For continuously expert-controlled rollouts, recorded robot poses and timestamps are converted into local waypoint targets representing forward displacement, lateral displacement, and yaw. Navigation supervision is applied only to valid expert waypoint targets. Gym-UnrealCV adaptation introduces no additional current-person segmentation or future RGB/amodal mask prediction losses. The policy continues to use current-target and future representations from the pretrained world model when learning tracking actions.

\section{Additional World Model Evaluation}
\label{sec:supp_world_model_eval}

\begin{table}[t]
\centering
\caption{World-model performance on EVT-Bench. Mask AP and IoU are reported as percentages.}
\label{tab:supp_world_model_metrics}
\small
\setlength{\tabcolsep}{2pt}
\renewcommand{\arraystretch}{1.12}
\begin{tabular*}{\columnwidth}{@{}c@{\extracolsep{\fill}}cccc@{}}
\toprule
\multicolumn{3}{c}{Current perception} & \multicolumn{2}{c}{Future prediction} \\
\cmidrule(lr){1-3}\cmidrule(lr){4-5}
Mask AP$_{50}$ & Mask AP$_{75}$ & Target IoU & Amodal IoU & RGB SSIM \\
\midrule
81.2 & 71.3 & 84.1 & 59.4 & 0.72 \\
\bottomrule
\end{tabular*}
\end{table}

\begin{figure}[t]
\centering
\includegraphics[width=\linewidth]{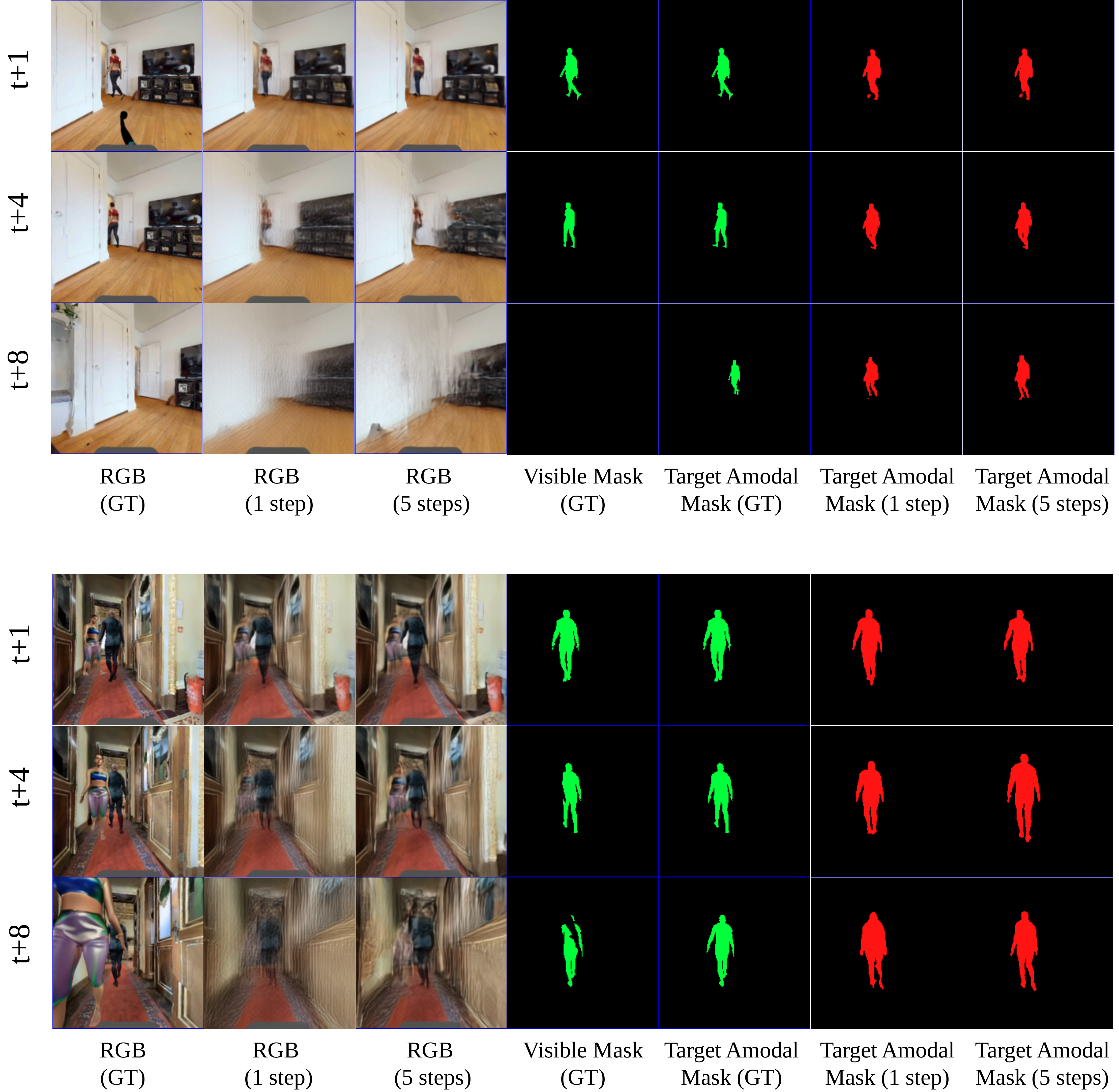}
\caption{Comparison of one- and five-step future predictions on EVT-Bench. Each example shows RGB and amodal target mask predictions at $t+1$, $t+4$, and $t+8$ from top to bottom. Ground-truth RGB frames, visible target masks, and amodal target masks are provided for reference.}
\label{fig:126}
\end{figure}

\begin{figure*}[t]
\centering
\includegraphics[width=\linewidth]{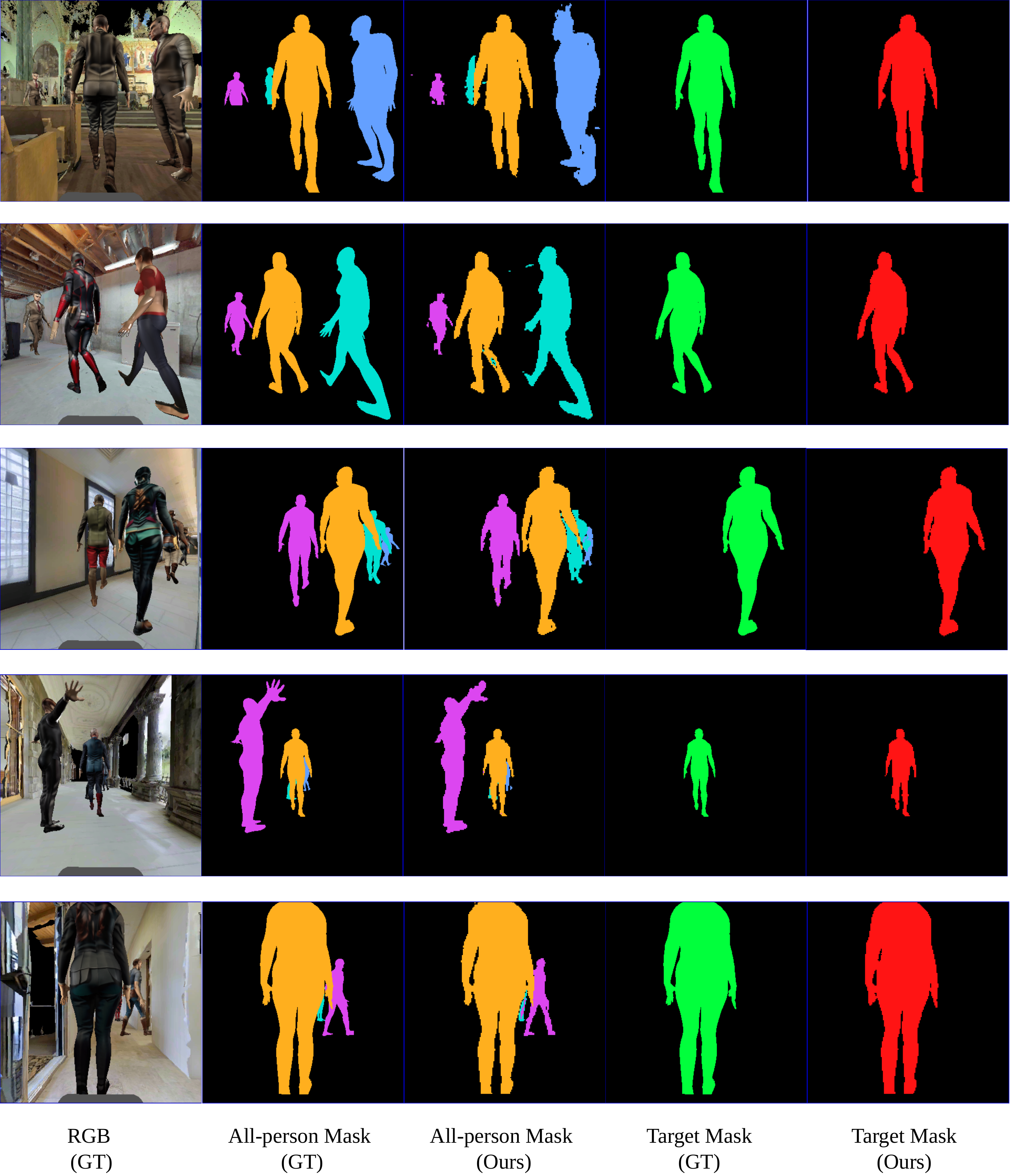}
\caption{Current person instance segmentation and language-guided target selection on EVT-Bench. Each row shows, from left to right, an RGB observation, ground-truth and predicted person instance masks, and ground-truth (green) and predicted (red) target masks. All masks represent visible person regions at the current time.}
\label{fig:111}
\end{figure*}

\begin{figure*}[t]
\centering
\includegraphics[width=\linewidth]{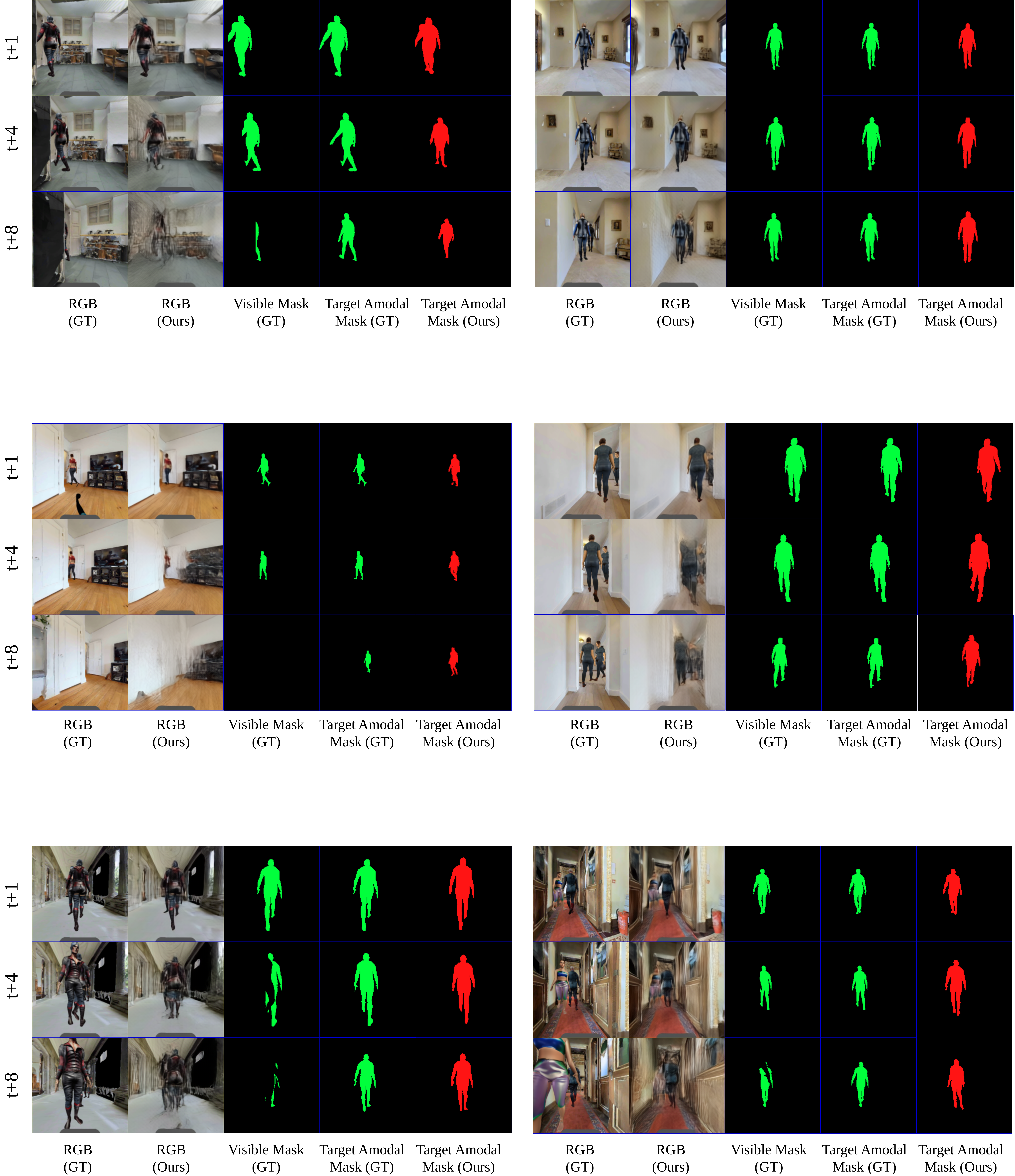}
\caption{Future RGB and amodal target mask predictions on EVT-Bench. Within each example, rows correspond to $t+1$, $t+4$, and $t+8$ from top to bottom. Columns show, from left to right, ground-truth RGB, predicted RGB, ground-truth visible target masks, ground-truth amodal target masks, and predicted amodal target masks. Visible masks are included to illustrate target occlusion. These visualizations are generated offline using five denoising steps.}
\label{fig:12}
\end{figure*}

Table~\ref{tab:supp_world_model_metrics} reports the current-perception and future-prediction performance on EVT-Bench using the same Stage~II checkpoint as in Table~6 of the main paper, with five denoising steps used for future prediction. The EVT-Bench data used for training and evaluation are constructed from its official training and testing splits, respectively. Figures~\ref{fig:111} and~\ref{fig:12} present additional current-perception and future-prediction examples from the same checkpoint, respectively. Figure~\ref{fig:111} illustrates the model's ability to separate nearby person instances and select the designated target across variations in target scale and distractor appearance.

Figure~\ref{fig:12} further illustrates target prediction under occlusion. As the prediction horizon increases, RGB details become less distinct, while amodal masks continue to indicate the target's approximate location and body extent. When the target is fully occluded, the corresponding ground-truth RGB frame contains no visible target pixels, whereas the amodal annotation still defines its full projected extent. The predicted amodal masks approximate this extent even when the visible mask is empty, providing an explicit spatial representation of the occluded target. These spatial cues can help the policy maintain tracking through temporary occlusions, consistent with the gains from amodal supervision in Table~5 of the main paper.

Figure~\ref{fig:126} compares predictions obtained with one and five denoising steps using the same Stage~II checkpoint as in Table~6 of the main paper. In these examples, target-specific spatial cues are already present in the one-step outputs. The policy comparison in Table~6 of the main paper further shows that five passes increase inference latency without improving SR or TR. Together, these results suggest that a single DiT pass already yields predictive representations useful for tracking, while further refinement of future outputs does not necessarily improve action prediction.

\begin{figure}[t]
    \centering
    \includegraphics[width=0.52\linewidth]{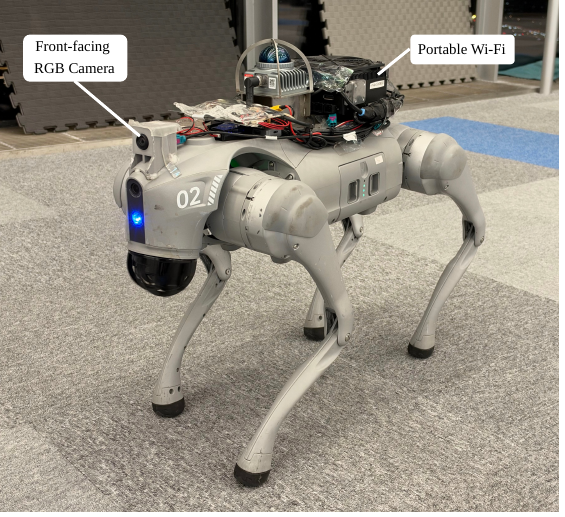}
    \caption{Unitree Go2 platform for real-world evaluation. The robot is equipped with a forward-facing RGB camera and a portable Wi-Fi device for communication with the remote GPU server running UniTWM.}
    \label{fig:go2}
\end{figure}

\section{Real-World Deployment Details}
\label{sec:supp_deployment}
\subsection{Robot Platform}
We evaluate UniTWM on a Unitree Go2 quadruped robot equipped with a single forward-facing RGB camera (Fig.~\ref{fig:go2}). The model runs on a remote GPU server that communicates with the robot over Wi-Fi.

\subsection{Inference Pipeline}
\label{sec:supp_inference_pipeline}
\begin{figure*}[t]
\centering
\includegraphics[width=\linewidth]{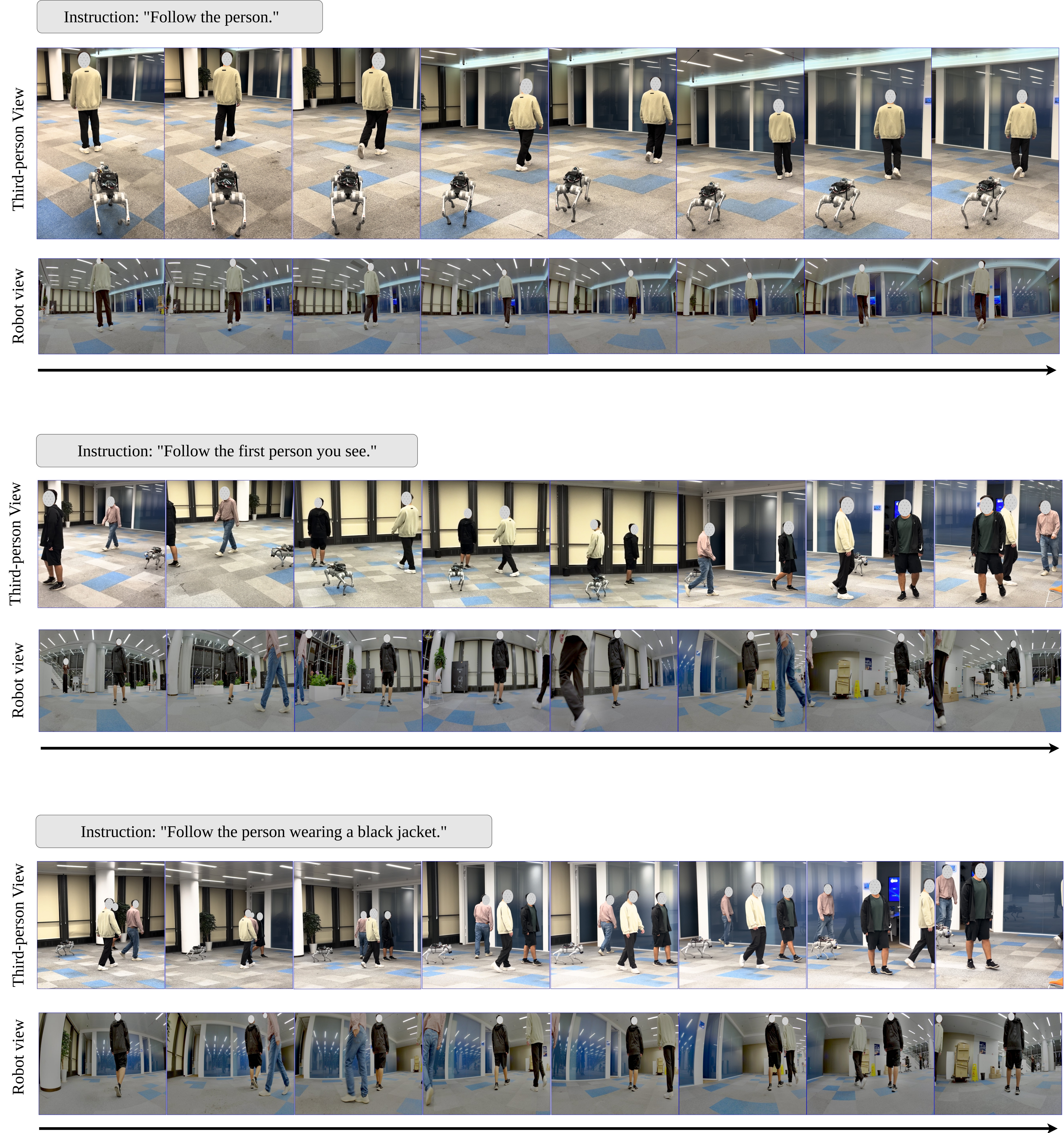}
\caption{Real-world language-guided tracking with UniTWM on the Unitree Go2. From top to bottom, the sequences show single-person following, following the first observed person, and tracking a target specified by appearance. Each sequence presents third-person views above and robot observations below, with time progressing from left to right.}
\label{fig:123}
\end{figure*}

During deployment, the robot transmits forward-facing RGB observations to a remote GPU server over Wi-Fi. At each decision step, the server updates the observation history and runs a single DiT forward pass to segment the people in the current frame, identify the language-specified target, and extract predictive features. The VLM combines the current target representation and historical target memory with RGB observations and the language instruction, while its decision token attends to future key--value features through the MoT interfaces. The current target representation is also cached for use as historical target memory in subsequent decisions. The action head predicts a sequence of local tracking waypoints, which are sent to the robot and converted into linear and angular velocity commands for execution. Subsequent observations provide feedback for the next decision, completing the closed-loop tracking process. Figure~\ref{fig:123} presents representative real-world tracking sequences. The real-world experiments were limited to evaluating robotic tracking performance and did not investigate participants' behavioral or physiological characteristics. We have confirmed that these experiments do not require IRB approval. All participants provided informed consent to the recording and publication of their images.

\end{document}